\documentclass[10pt]{article}
\usepackage[preprint]{tmlr}
\usepackage{amsmath,amssymb}
\usepackage{graphicx}
\usepackage{booktabs,tabularx,array}
\usepackage{enumitem}
\setlist{itemsep=1pt,topsep=3pt,parsep=0pt}
\usepackage{hyperref}
\usepackage{xcolor}
\hypersetup{colorlinks=true,linkcolor=black,citecolor=blue!50!black,urlcolor=blue!50!black}
\usepackage{url}
\usepackage{caption}
\usepackage{xurl}

\newcommand{\RQ}[1]{\textbf{RQ#1}}

\title{\raggedright Measure, Then Decide:\\ Small Vision-Language Models for Reading Charts}
\author{\name Rishabh Upadhyay \email uhrishabh@gmail.com \\
        \addr Inception 42, Abu Dhabi, United Arab Emirates}

\begin{document}
\maketitle
\begin{abstract}
Can a small open vision-language model (VLM) that runs on one GPU, so that charts never leave the firm, make rule-based trading decisions from chart images alone? We find that it can, if it is trained to measure rather than to decide: the model writes down the price levels the rule needs, and ordinary code applies the rule.
Our benchmark uses Nasdaq-100 futures charts with no ticker and no price labels. Each example shows one intraday session at three time scales, and four tasks, such as which trade setup is present (breakout, failed breakout, pullback or none), are labelled by fixed rules over 16 price levels on the charts, for example the previous day's high or the volume-weighted average price (VWAP), each measured as a distance from the current price.
Fine-tuned this way, a single Qwen or Gemma reader (9--12B parameters) reaches a setup macro-F1 of .78--.83, and taking the median of several readers' measurements before applying the rule gives .82--.85. The same models score .08--.22 without fine-tuning and .37--.59 when fine-tuned to predict the label directly; writing the rule into that training prompt made Qwen and Gemma worse, not better, in 11 of 12 cases (two models, six test periods).
Without retraining, the readers also handle 13 rules they were never trained on (mean macro-F1 .90 on the sealed 2022 test), and the five-reader ensemble loses only .01--.07 on five chart styles not seen in training. On our own chart style a hand-written pixel parser that knows the renderer does as well or better, but it drops to .19--.56 on the new styles until it is reconfigured for them, where the readers need at most new colour names in the prompt.
As a reference we run a proprietary frontier model (gpt-6.2-sol) through the same pipeline: our ensemble reaches 87--92\% of its score in every period from 2021 to early 2026, including two held-out periods opened only after the ensemble was fixed. Our ensemble has the lower average measurement error; in an exploratory diagnostic, the frontier model got more of the rule's threshold comparisons right on the same examples, and that pattern tracked setup accuracy. In an ablation on 2021--2022, stating the rule raised the frontier model's score from .50--.54 to .95--.96, while exact measurements without the rule barely helped, which is why we leave the rule to code.
A single reader takes a median 6.7--9.9\,s per example on one H100 GPU, against 42--175\,s per frontier-model read-then-code request.

\end{abstract}

\section{Introduction}\label{sec:intro}

Many trading decisions are rules that a person checks by looking at a chart.
One rule in our benchmark flags a long \emph{opening-range breakout} in Nasdaq-100 futures: the opening range is the high and low of the first 30 minutes of the regular session, and the breakout fires when price is above the range high and at least one of the previous nine 1-minute bars closed at or below it (checked only after 10:10).
Checking such a rule means reading a few price levels off the chart and comparing them.
We study the setting in which the system receives only the rendered charts, as a person at a trading screen does, and must run on premises: the charts, positions and signals may not leave the firm, and inference must fit on one GPU.
Vision-language models (VLMs) can read charts \citep{masry2022chartqa,wang2024charxiv}, but this setting excludes hosted frontier models and leaves small open VLMs that a firm can fine-tune and run itself.
We show that such models make these decisions well if they are trained to \emph{measure, then decide}: the model reads the chart and writes down the price levels the rule needs (for the breakout above, the opening-range high and the recent one-minute closes), and ordinary code applies the rule to those numbers.
Trained this way, a single 9B or 12B reader reaches a setup macro-F1 of .78--.83, and a small ensemble reaches 87--92\% of a hosted frontier model running the same pipeline, in every period from 2021 to early 2026.

\paragraph{Why measure rather than decide.}
The natural alternatives fail.
Out of the box, small open VLMs score .07--.22 on the 2021--2022 setup task, below the .25 expected from guessing at class frequencies.
Fine-tuned to predict the label directly, they reach .29--.59, and writing the rule into the fine-tuning prompt makes Qwen and Gemma worse, not better, in 11 of 12 cases (two models, six test periods).
A frontier model shows where the difficulty lies, at least for that model: on 2021--2022, gpt-6.2-sol scores .50--.54 without the rule, giving it the exact true measurements instead of the charts barely helps (.53--.55), and stating the rule raises it to .95--.96.
For that model, knowing the rule mattered far more than reading the chart precisely.
Writing the rule into our small models' prompts did not work in the same way, so we leave the rule to code and train them only to read.
We use the frontier model only as a reference for how far a much stronger model can go; its size is undisclosed, it is available only as a hosted service, and it is not a deployable option in this setting.

\paragraph{Benchmark.}
We build the benchmark from Nasdaq-100 E-mini futures (NQ), 2018 to early 2026.
Each example shows one session at one decision time as three charts with 30-minute, 5-minute and 1-minute bars, with no ticker and no price-axis labels.
Four tasks are labelled by fixed rules: the trading \emph{setup} (failed breakout, breakout, pullback in a trend, or none), the trend \emph{regime}, the position of price relative to the volume-weighted average price (VWAP), and its position relative to the previous day's range.
The rules use 16 measurements, such as the previous day's high, the opening-range high or the lowest low of the last 30 one-minute bars, each expressed as its signed distance from the current price in units of the mean high--low range of the last 14 five-minute bars, which we call ATR.
We compute the true measurements and labels from the price data behind the charts; applying a rule to the true measurements reproduces its label exactly, so we can score the intermediate measurements as well as the final label.
A system with that data could apply the rule directly; the benchmark uses it only to score systems that see the charts alone.
Most chart benchmarks score answers to questions about a single chart, with recent work extending this to several charts \citep{zhu2025multichartqa}; here each decision combines measurements from three aligned views of one session under a known rule.
We score every system with macro-F1, the unweighted mean of the per-class F1 scores, so rare setups weigh as much as the frequent \emph{none} class; setup macro-F1 was the planned primary endpoint.

\paragraph{Questions and answers.}
We organise the study around five questions.
We recorded dated plans before the corresponding runs for the sealed 2022 test, the baselines and H3; some later plans were written after earlier results were known, and Section~\ref{sec:prereg} gives the dates, the deviations and every analysis added later.
\begin{itemize}
  \item \RQ{1} \emph{For a fixed small backbone and training set, which supervision target works best?}
  H1: training the model to output the 16 measurements and executing the rule in code beats training it to predict the label directly, with or without the rule in its prompt.
  \emph{Supported} (Section~\ref{sec:res-h1}): by .21--.42 over direct prediction for all three backbones in every period, and by .29--.43 over rule-in-prompt fine-tuning for Qwen and Gemma (we did not train Phi-4 with the rule in its prompt).
  \item \RQ{2} \emph{Is the hard part reading the chart or knowing the rule?}
  H2: on the 2021--2022 setup task, stating the rule raises gpt-6.2-sol's macro-F1 far more than raising its reasoning effort or replacing the charts with the true measurements while the rule is omitted.
  \emph{Supported} (Section~\ref{sec:res-h2}): stating the rule adds .42--.47; the true measurements without the rule add .02--.03, and the highest reasoning effort without the rule scores .50--.53.
  \item \RQ{3} \emph{What predicts the accuracy of a measure-then-decide reader?}
  H3 (planned): a reader's macro-F1 follows from its mean measurement error, as predicted by adding independent noise of the same size, per measurement, to the true measurements.
  H3$'$ (exploratory, formulated after H3 failed): the share of examples on which a reader gets every comparison in the rule right ranks readers by macro-F1.
  \emph{H3 not supported} (Section~\ref{sec:res-h3}): our ensemble has a lower average measurement error than the frontier model in every period, yet a lower score, and the independent-noise baseline under-predicts each of the six fine-tuned checkpoints and the hosted reference in Table~\ref{tab:mech}.
  \emph{H3$'$ supported} on the readers we analysed, without a separate test set: the share of examples with all 18 comparisons of the setup rule right orders the seven 2021 readers exactly as macro-F1 does, and the frontier model has the higher share in every period.
  \item \RQ{4} \emph{Is the gain stable?}
  H4: the gain over direct prediction is positive in every test period and for a second training seed, and the frozen readers stay accurate on chart renderings withheld from training and on rules they were not trained for.
  \emph{Supported} (Section~\ref{sec:res-h4}): the gain has a 95\% interval above zero in every period and for both seeds on 2021; single readers reach a mean macro-F1 of .90 on 13 new rules, and the five-reader ensemble loses .01--.07 on five withheld chart styles.
  \item \RQ{5} \emph{Is it usable?}
  H5: the same measurements give the trade direction; requiring all readers to agree raises signal precision to the frontier model's level; and one reader runs in seconds per example on one GPU.
  \emph{Partly supported} (Section~\ref{sec:res-h5}): when the ensemble's setup is right its side is right on 99.7--100\% of examples; unanimity raises precision from 78--84\% to 88--95\%, close to the frontier model's 92--94\%, but at about half its recall; one reader takes a median 6.7--9.9\,s per example on one H100 GPU.
\end{itemize}

\paragraph{Contributions.}
\begin{enumerate}
  \item \textbf{A chart-decision benchmark with known rules}: about 2,750 examples per year from 2018 to 2025 plus 58 trading days of 2026, four rule-labelled tasks, true values for all 16 measurements, a sealed year, and two held-out periods.
  \item \textbf{A matched comparison of supervision targets} on three open backbones, showing that training to measure, with the rule in code, beats training to predict the label, with or without the rule in the prompt (rule in the prompt: Qwen and Gemma only).
  \item \textbf{A controlled frontier ablation} showing that, for that model and task, omitting the rule costs far more than imperfect reading.
  \item \textbf{Diagnostics} that separate reading errors from decision errors, including a failed planned noise model and the comparison-level account that replaced it.
  \item \textbf{Deployment measurements}: direction, reuse for new rules, behaviour under restyled charts, a comparison with a hand-written pixel parser, selective prediction, and latency on one GPU.
\end{enumerate}

\paragraph{What remains.}
The frontier model, which cannot run on premises, stays ahead of our ensemble by .07--.12 macro-F1 in the same read-then-code pipeline; in an exploratory diagnostic, it gets more of the rule's threshold comparisons right on the same examples despite a larger average reading error, and that pattern tracks setup accuracy (Section~\ref{sec:res-h3}).
On charts from our own renderer a hand-written pixel parser that knows the renderer scores as well as our ensemble or better (.84--.86); it drops to .19--.56 on new chart styles until it is told each style, so the case for a learned reader is charts whose rendering is not known in advance (Section~\ref{sec:res-parser}).
The largest open model we fine-tuned, Phi-4-reasoning-vision-15B, scores .54--.59, below the 9B Qwen reader (.78--.81).

\section{Related work}\label{sec:related}

\paragraph{Where this paper fits.}
Three precedents are closest.
\citet{cohen2020trading} predict the labels of algebraically defined trading strategies directly from charts, which is our direct-prediction recipe; DePlot \citep{liu2023deplot} and SIMPLOT \citep{kim2025simplot} extract chart information before a language model reasons over it; and concept bottleneck models \citep{koh2020concept} supervise human-defined intermediate concepts and predict the label from them.
Our readers combine the last two ideas: they extract a fixed set of rule inputs, and a fixed program, not a model, makes the decision.
What we add is a matched comparison of direct prediction with this measurement interface and fixed executor, on the same small backbones and data, scored on the measurements, on each comparison in the rule and on the label, with a frontier model as reference.
The paragraphs below place each part in its literature.

\paragraph{Chart understanding benchmarks.}
Most chart benchmarks score the final answer to a question about a chart, and MultiChartQA \citep{zhu2025multichartqa} extends this to reasoning across several charts.
Our benchmark instead scores the measurements, each comparison in the rule and the final label, on three aligned views of one session: every label comes from a known rule, and the true values of the rule's inputs are available.
For context, FigureQA \citep{kahou2018figureqa} and DVQA \citep{kafle2018dvqa} used synthetic charts to test visual reasoning and data retrieval, and PlotQA \citep{methani2020plotqa} added questions grounded in real source data whose answers often have to be computed.
ChartQA \citep{masry2022chartqa} uses charts from web sources, with human-written and automatically generated questions that combine visual, logical and arithmetic reasoning, and has become a standard VLM evaluation.
Later benchmarks widen coverage and difficulty: ChartBench \citep{xu2023chartbench} tests inference on charts that often lack value annotations, MMC \citep{liu2024mmc} and ChartX \citep{xia2024chartx} broaden chart types and tasks, CharXiv \citep{wang2024charxiv} uses figures from scientific papers, and ChartQAPro \citep{masry2025chartqapro} adds diverse formats and question types.
Evaluations find chart-comprehension errors in current VLMs \citep{islam2024lvlmchart}, as well as failures on elementary visual judgements such as whether two lines intersect \citep{rahmanzadehgervi2024blind}.

\paragraph{Chart derendering and task-relevant extraction.}
Several models are trained to recover structure from charts.
Pix2Struct \citep{lee2023pix2struct} pre-trains on parsing screenshots into structure, MatCha \citep{liu2023matcha} adds math reasoning and chart derendering objectives, UniChart \citep{masry2023unichart} pre-trains on chart-specific tasks, and ChartReader \citep{cheng2023chartreader} derenders charts without hand-written heuristics.
ChartOCR \citep{luo2021chartocr} combines learned keypoint detection with chart-type-specific rules to extract the underlying data.
Instruction-tuned chart models include ChartLlama \citep{han2023chartllama} for understanding and generation, the MMC assistant \citep{liu2024mmc}, ChartVLM \citep{xia2024chartx} and ChartGemma \citep{masry2025chartgemma}.
Closest to our recipe, DePlot \citep{liu2023deplot} translates a plot into a table and lets a language model reason over it, including a variant that writes and executes Python; SIMPLOT \citep{kim2025simplot} extracts only the chart elements needed for reasoning before building the table.
In our setting each task has a fixed rule supplied in advance, the rules share one set of 16 measurements that the reader is trained to recover, and we compare this supervision target with direct label prediction on the same backbones and training data.

\paragraph{Images of prices in finance.}
\citet{jiang2023reimagining} predict future returns from images of price and volume histories, and \citet{sezer2018cnn} classify buy, sell and hold labels from images built from technical indicators.
Closest to our setting, \citet{cohen2020trading} train image classifiers to reproduce the labels of algebraically defined trading strategies from candlestick charts; this corresponds to our direct-prediction recipe, which we compare against measurement supervision with modern VLMs.
Multimodal language models brought analysis and question answering over financial charts: FinVis-GPT \citep{wang2023finvisgpt} targets financial chart analysis, FinTral \citep{bhatia2024fintral} includes a multimodal financial model built on Mistral-7B, and FinAgent \citep{zhang2024finagent} is a tool-augmented trading agent that combines market charts, numerical data and news.
Benchmarks test financial multimodal understanding broadly \citep{gan2025mmefinance,luo2025finmme,liu2025visfineval} and financial charts specifically.
FinChart-Bench \citep{shu2026finchartbench} evaluates 26 VLMs on 1,200 real financial charts with true/false, multiple-choice and open questions and reports weak spatial reasoning and instruction following; StockGenChaR \citep{qiu2025stockgenchar} evaluates stock-chart captioning; and \citet{hu2026candlesticks} benchmark return forecasting from multi-scale candlestick charts, finding that most tested VLMs do well mainly in persistent trends.
Like \citet{hu2026candlesticks}, we show the same instrument at several time scales, but we do not forecast: our labels are fixed functions of the session up to the decision time, so the benchmark isolates how well a model reads the chart and applies the rule, not how predictable the market is.

\paragraph{Programs as the reasoning step.}
Chain-of-thought prompting \citep{wei2022cot} elicits intermediate reasoning steps, and self-consistency \citep{wang2023selfconsistency} samples several reasoning paths and aggregates their answers.
Program-aided methods hand the computation to an interpreter: PAL \citep{gao2023pal} and Program of Thoughts \citep{chen2023pot} generate code that is executed to obtain the answer, Toolformer \citep{schick2023toolformer} learns when to call external tools, and FinQA \citep{chen2021finqa} pairs financial questions with executable reasoning programs.
In vision, neural-symbolic VQA \citep{yi2018nsvqa} recovers a symbolic scene representation and executes a program over it, and ViperGPT \citep{suris2023vipergpt} and VisProg \citep{gupta2023visprog} compose visual operations with generated programs.
Concept bottleneck models \citep{koh2020concept} likewise train a network to predict human-defined intermediate concepts and then predict the label from them; in our case the concepts are continuous measurements, the second stage is a fixed program rather than a learned head, and the same measurements serve rules that were not used in training.
Our recipe is the case where the program is known and fixed, and only its inputs must be learned from pixels.
What we add is a controlled measurement of how much this choice of supervision target matters for small VLMs, and how it compares with a frontier model given the same program.

\paragraph{Under-specified tasks.}
\citet{damour2022underspecification} use \emph{underspecification} for training pipelines that admit many predictors with equal held-out performance but different behaviour in deployment.
We use the word in its task sense: the prompt does not state the rule that defines the label.
\citet{min2020ambigqa} study questions with several plausible interpretations, \citet{tamkin2023ambiguity} vary instruction ambiguity and the number of examples to study how models infer the intended task, and \citet{yang2026prompts} examine requirements that LLM prompts leave unstated.
Our frontier ablation gives a visual counterpart: crossing the input (charts or true measurements) with the rule (omitted or stated) measures how much supplying the rule, or the true measurements, changes the score.

\paragraph{Small specialised models.}
LoRA \citep{hu2022lora} reduces the number of trainable parameters, and QLoRA \citep{dettmers2023qlora} also reduces memory by quantizing the frozen weights, so open models can be adapted on one GPU.
For text tasks, distilling step-by-step \citep{hsieh2023distilling}, specialisation for multi-step reasoning \citep{fu2023specializing} and task-specific LoRA adapters \citep{zhao2024loraland} show that small specialised models can approach or exceed much larger general ones.
We study the visual counterpart with current open VLMs \citep{qwen2026qwen35,gemma2026gemma4,aneja2026phi4rv} and find that the supervision target matters more than specialisation alone: the same backbones fine-tuned to predict the label directly stay far behind.

\paragraph{Ensembles and selective prediction.}
Deep ensembles combine the predictions of independently trained models to improve accuracy and uncertainty estimates \citep{lakshminarayanan2017ensembles}.
Selective classification lets a model abstain and evaluates its risk as coverage varies \citep{elyaniv2010selective,geifman2017selective,geifman2019selectivenet}.
Our ensemble aggregates measurements rather than predictions: it takes the median of the readers' measurements and applies the rule once. For selective prediction, reader agreement decides whether to emit a signal: the ensemble's signal is emitted only when every reader's own setup and side match it. Section~\ref{sec:ensemble} gives the members in each period.

\section{Benchmark and protocol}\label{sec:benchmark}

\begin{figure}[t]
\centering
\includegraphics[width=\linewidth]{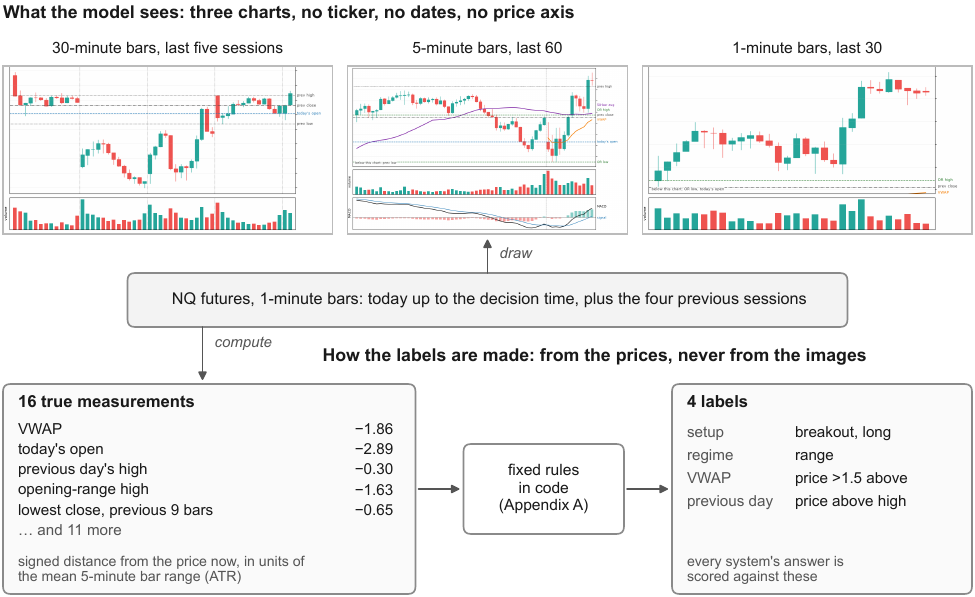}
\caption{How one example is built and labelled. From 1-minute price data (the current session up to the decision time, plus the four previous sessions for context) we draw three charts, which are all a model sees (top), and compute 16 true measurements, from which fixed rules give the four labels (bottom). Applying the rules to the true measurements reproduces the labels exactly. The example is the held-out worked example of Appendix~\ref{app:examples} (2026-01-23, 10:30 ET). The charts are shown without their title line; Figure~\ref{fig:example2026} shows them in full, with the names of the lines.}
\label{fig:inputs}
\end{figure}

Figure~\ref{fig:inputs} shows the idea of the benchmark: one price history feeds two paths.
Along one, it is drawn as three charts, which are all a model sees.
Along the other, the 16 measurements are computed exactly from the prices, and fixed rules turn them into the four labels.
Because both the true measurements and the rules are known, we can score a system's reading (its 16 numbers against the true ones) separately from its decision (the label), and tell whether a wrong label comes from a misread level or from a wrong comparison.
The rest of this section gives the data, the charts, the measurements, the tasks, the splits and the scoring.

\subsection{Data and decision points}
We use CME Globex one-second bars of Nasdaq-100 E-mini futures (NQ) from Databento, aggregated to one-minute bars labelled by their opening time, for the front-month contract of each day, with raw (not back-adjusted) prices.
The data licence does not allow redistribution, but the code, the list of sessions and decision times, and the scripts that draw the charts are available on request, and anyone with the same data can rebuild the benchmark from them (see the Code and data availability statement).
We use regular trading hours, 09:30--16:00 US Eastern time.
VWAP is the session VWAP from 09:30, the volume-weighted mean of each one-minute bar's typical price (high + low + close)/3; roll dates come from a fixed roll calendar that is part of the code.
A session is used if it has at least 385 of its 390 one-minute bars, a previous session and 20 sessions of history, and does not fall within four calendar days after a contract roll, so that the previous day's levels are on the same contract.
The 385-bar filter looks at the whole session and is therefore a retrospective selection of sessions; it removes half days and sessions with gaps in the data.
Each eligible session gives 12 decision points, at 10:00, 10:30, \ldots, 15:30.
At a decision point, the charts, the measurements and the labels use only bars that end at or before the decision time.
The 30-minute chart shows the previous four sessions as context, so the first charts of a split can show bars from the end of the previous split; no label or output of an earlier split is used.

\subsection{Charts}

Each example is three PNG images of the same session at the same decision time (Figure~\ref{fig:inputs}), drawn with matplotlib at a fixed geometry (1000\,$\times$\,550 pixels for the 30- and 1-minute charts, 1000\,$\times$\,640 for the 5-minute chart):
\begin{itemize}
  \item 30-minute candles over the last five sessions (the current one up to the decision time), with today's open and the previous day's high, low and close;
  \item the last 60 five-minute candles, with today's open, today's VWAP, a 50-bar simple moving average, the previous day's levels, the opening-range high and low, a volume panel and a moving average convergence/divergence (MACD, 12/26/9) panel;
  \item the last 30 one-minute candles, with VWAP, today's open, the previous close and the opening-range lines, and a volume panel.
\end{itemize}
The right edge of every chart is the decision time.
Each chart has its own vertical scale, set by its candles (and, on the five-minute chart, by the VWAP and moving-average lines), with 5\% padding.
Horizontal lines are named in the right margin; a level outside a chart's price range is listed as ``above'' or ``below'' instead of drawn.
The charts show no ticker, no dates and no price-axis labels, and the prompts say only ``a futures market''.
The rendering code and the configurations of the five restyled variants used in Section~\ref{sec:results} are part of the code.

\subsection{Measurements and unit}
Table~\ref{tab:nums} lists the 16 measurements and where each can be read.
Each is the signed distance from the current price (the close of the last complete bar), divided by a unit $u$: the mean high--low range of the last 14 five-minute bars, which at 10:00 includes bars of the previous session.
We write $u$ as ATR for brevity; it is a short-horizon range without the gap term of the usual average true range \citep{wilder1978new}.
The unit is not drawn: the reader prompt describes it in words (``average 5-minute candle ranges'') and asks for each value to one decimal, so a reader must judge it from the candle sizes on the five-minute chart and carry it across charts with different scales.
Positive values are above the current price.
In the example of Figure~\ref{fig:inputs}, the previous day's high lies 0.30 units below the current price, so its target is $-0.30$, written $-0.3$.
To produce it, the reader finds the line named for that level in whichever chart shows it, judges its distance from the last close against the typical five-minute candle, and writes that distance in those units.
By construction every measurement is drawn on at least one chart for every example (Table~\ref{tab:nums}): the 30-minute chart always contains the previous session and today's bars, so the previous day's levels, today's open, high and low, and the opening range (today's first 30-minute candle) are always inside its price range, and the five-minute chart's scale always includes the VWAP line.

\begin{table}[t]
\centering
\small
\caption{The 16 measurements and where they are drawn. Closes exclude the current bar; highs and lows include it, as in the labelling code.}
\label{tab:nums}
\begin{tabularx}{\linewidth}{@{}Xl@{}}
\toprule
Measurement & Always drawn on \\
\midrule
VWAP & 5-min line (also 1-min when in range) \\
today's open & 30-min line (also 5-, 1-min) \\
previous day's high, low & 30-min candles and lines \\
opening-range high, low (first 30 min) & 30-min first candle; 5-, 1-min lines \\
today's high, low so far & 30-min candles \\
lowest, highest close of the previous 9 one-min bars & 1-min candles \\
lowest, highest close of the previous 14 one-min bars & 1-min candles \\
lowest low, highest high of the last 15 one-min bars & 1-min candles \\
lowest low, highest high of the last 30 one-min bars & 1-min candles \\
\bottomrule
\end{tabularx}
\end{table}

\subsection{Tasks and labels}
Four tasks are labelled by fixed rules that take the 16 measurements and, for the opening-range breakout, the decision time.
The 2018--2021 labels come from a separate builder that computes the setups from the bars; the shared executor, the code that turns the readers' measurements into labels, reproduces every one of them exactly from the true measurements, and it generated the 2022--2026 labels directly. The same executor is used in all analyses; the code is available on request, and the exact inequalities, with the sources of the ideas behind them, are given in Appendix~\ref{app:rules}.
\begin{itemize}
  \item \textbf{Setup} (4 classes, checked in this order; the first that fires is the label).
  \emph{Failed breakout}: the lowest low of the last 30 one-minute bars is below the outer low (the lower of the previous-day low and the opening-range low), today's low is below it, and price is now more than 0.25 ATR above it (mirrored for highs).
  \emph{Breakout}: price is above the opening-range high and one of the previous nine one-minute closes was at or below it, or price is above the previous day's high and one of the previous 14 closes was at or below it (mirrored for lows).
  \emph{Pullback in a trend}: price is more than 1 ATR above today's open and above VWAP, and the lowest low of the last 15 one-minute bars is less than 0.25 ATR above VWAP (mirrored).
  \emph{None} otherwise.
  \item \textbf{Regime} (3 classes): up-trend if price is at least 3 ATR above today's open and in the top quarter of today's range, down-trend for the mirror case, range otherwise.
  \item \textbf{VWAP} (4 classes): price more than 1.5 ATR above VWAP; 0--1.5 above (including equality); 0--1.5 below; more than 1.5 below.
  \item \textbf{Previous day} (4 classes): above the previous high; in the upper half of the previous range (including the midpoint); in the lower half; below the previous low.
\end{itemize}
Every setup except \emph{none} has a side, long or short, given by the same rule (for example, a breakout above a high is long).
The long and short versions of one setup both qualify in 2 of the 14,508 test examples; the code then takes the long side.
The opening-range breakout is only checked when more than 40 minutes have passed since the 09:30 open, and the executor therefore takes the decision time as well as the 16 measurements. The gate changes none of the 14,508 true labels; applied identically to every system's predicted measurements, it changes 1 of our ensemble's 14,508 labels and none of the frontier model's.
In 2022 the setup classes are 8.7\% failed breakout, 13.6\% breakout, 13.3\% pullback and 64.5\% none.
Applying the rules to the true measurements reproduces every stored label.

\paragraph{What rounding changes.}
Readers write each measurement to one decimal, so even a perfect reader loses something to rounding; this check uses the true measurements, not the images.
Executing the rules on the true measurements rounded to one decimal changes 2.4--2.9\% of setup labels and gives a setup macro-F1 of .961--.965 in every test period (.99--1.00 for the other tasks); at two decimals it gives .997--.998.
This is the decision loss from rounding otherwise exact inputs, not an image-reading result; it is a reference point, not a strict upper bound, since reading errors can also undo a rounding flip.

\subsection{Splits}
Table~\ref{tab:splits} gives the splits, the date of the written plan for each, and when it was first scored.
All training uses 2018--2019.
Validation 2020 is used to pick each model's checkpoint and to choose the ensemble.
We used 2021 for iterative development: it was scored many times during the study, so results on 2021 are not confirmatory.
The 2022 test was sealed until the planned systems were frozen; each frozen configuration was scored on it once, and configurations planned later (listed below) were scored after it had been opened.
Prices from the test periods had been used earlier, outside this study: to evaluate trading strategies in a previous phase of this project, and in an unrelated forecasting study (2021--2022 as training data, 2023--2024 as validation data, 2025 to early 2026 as test data). Those experiments used price series and trading returns, not these charts, labels, models or prompts, and nothing from them was carried into this study.
Within this study, 2025 and early 2026 were not read before the holdout was opened, and data after 5 April 2026 is not read at all.

\begin{table}[t]
\centering
\small
\caption{Splits. Examples = sessions $\times$ 12 decision times. Dates are in 2026: when the written plan for the split was recorded, and when its first results were produced.}
\label{tab:splits}
\begin{tabular}{@{}llrrll@{}}
\toprule
Split & Period & Sessions & Examples & Plan & First scored \\
\midrule
Train & 2018--2019 & 452 & 5,424 & -- & -- \\
Validation & 2020 & 227 & 2,724 & -- & -- \\
Development & 2021 & 233 & 2,796 & -- & many times \\
Sealed test & 2022 & 230 & 2,760 & 24 Nov & 26 Nov \\
Test & 2023 & 228 & 2,736 & 8 Dec & 10 Dec \\
Test & 2024 & 230 & 2,760 & 8 Dec & 10--11 Dec \\
Holdout & 2025 & 230 & 2,760 & 10 Dec & 10 Dec \\
Holdout & 2 Jan--5 Apr 2026 & 58 & 696 & 10 Dec & 10 Dec \\
\bottomrule
\end{tabular}
\end{table}

\subsection{Frontier subset}
Frontier calls are slow and rate-limited, so gpt-6.2-sol is scored on 600 examples per test period.
With $D$ the sorted list of the period's sessions and $k=\lfloor |D|/50 \rfloor$, the sample is the sessions $D_0, D_k, D_{2k}, \ldots$ up to 50 of them, each with all 12 decision points; for early 2026 ($|D|=58$, $k=1$) this is the first 50 sessions.
Because $k$ is rounded down, the sample stops early: the last 31--36 sessions of each full year (from early November) and the last 8 of early 2026 are never sampled.
On these unsampled sessions our ensemble's setup macro-F1 differs from its score on the sampled sessions by $-0.08$ to $+0.06$, and every session-block interval of the difference includes zero, so we find no sign that the subset flatters our ensemble. The frontier model was not run on these sessions, so this check covers our side of the ratio only.
The sampler reproduces the 2021 and 2022 sets exactly, and the session lists are available with the code.
Every comparison with the frontier model pairs it with our systems on these same 600 examples, including all four cells of the frontier ablation.

\subsection{Metric and uncertainty}
We report macro-F1, the unweighted mean of the per-class F1 scores, recomputed from all predictions on each sample; a class with no true and no predicted example would count as F1 0, which does not occur at the period level.
A guesser that draws labels at the true class frequencies has a population per-class F1 equal to the class share, so its population macro-F1 is $1/K$: .25 for setup (finite-sample values differ slightly).
An output that cannot be parsed receives a fixed fallback label for each task (\emph{none} for setup, \emph{range} for regime, 0--1.5 above VWAP, upper half of the previous range); for the agreement filter, a fallback counts as no signal.
Parse rates are reported with each system.
Examples from the same session are dependent, so all confidence intervals come from a session-block bootstrap \citep{kunsch1989jackknife}: we resample sessions with replacement (1,000 resamples, fixed seed), recompute macro-F1 on each resample, and take the 2.5th and 97.5th percentiles.
Differences and ratios between two systems are computed on the same resampled sessions, so their intervals are paired.
Intervals are pointwise, for one period at a time, and they condition on the trained checkpoints; training variability is addressed separately by the seed comparison.
Because the 30-minute chart overlaps the previous four sessions, neighbouring sessions are not fully independent; Section~\ref{sec:results} checks the main intervals with week-long blocks.

\subsection{What was planned in advance}\label{sec:prereg}
We recorded dated plans before the corresponding runs, in documents that are available with the code \citep[in the spirit of][]{bertinetto2021preregistration}. They were not filed with an external registry, so the chronology rests on the dates written in the documents and on the timestamps of the result files.
Some follow-up plans were written after earlier results were known; we mark these below and list every deviation.
\begin{itemize}
  \item \emph{Planned before the corresponding outputs}: the sealed 2022 test and its new-rule test (24 Nov); the zero-shot, matched-length direct, and frontier direct and read baselines (26 Nov); the frontier reasoning-effort and true-measurement arms, the noise model of H3, and the seed and resolution checks (28 Nov, written after the first frontier results); the frontier arms with the written rule (30 Nov); the rule-in-prompt fine-tunes and the rule for choosing the ensemble on validation (7 Dec); the 2023--2024 test years (8 Dec); style shift for all six readers, full-2020 validation, and the holdout (10 Dec).
  \item \emph{Holdout system}: the holdout plan named the median of five readers (BEST-5) as the primary system, because one reader's weights had been deleted by mistake. BEST-5 was scored on both holdout periods on 10 Dec: setup macro-F1 .817 (2025) and .815 (2026) on the full periods, and 87.3\% and 87.4\% of the frontier model on the 600-example subsets. On 11--12 Dec, after seeing these results, we retrained the missing reader with identical settings on 2018--2019 and scored a six-reader ensemble on the holdout as well. BEST-5 remains the primary holdout result; the six-reader numbers are reported as secondary. On 2021--2024 the retrained reader and the ensemble that includes it agree with the originals to within .01 macro-F1.
  \item \emph{Not completed}: a third training seed was planned on 10 Dec, but the runs were cancelled when the cluster ran out of disk space and were not repeated, so seed results use two seeds.
  \item \emph{Added later, exploratory}: the comparison-level account H3$'$; Phi-4-reasoning-vision-15B as a third backbone (trained on 2018--2019, checkpoint picked on 2020, each test period scored once, 13--17 Dec); the paired test of the ensemble against the pixel parser; direction scoring; the agreement filter; latency; the rounding reference; and the rule checks above.
\end{itemize}

\section{Methods}\label{sec:methods}

\begin{figure}[t]
\centering
\includegraphics[width=\linewidth]{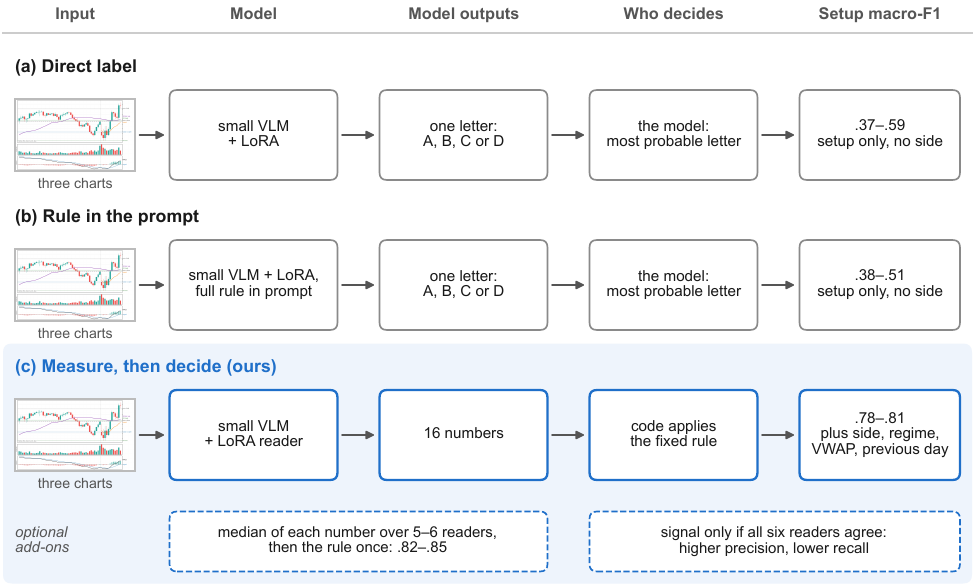}
\caption{The three fine-tuning recipes, each on the same backbone, data and number of steps. (a) and (b) train the model to output the setup letter, without or with the full rule in its prompt; (c), ours, trains it to write the 16 measurements and applies the rule in code, which also gives the side and the other three tasks; taking the median of several readers' numbers and requiring all readers to agree are optional additions (Section~\ref{sec:ensemble}). Scores are setup macro-F1, as ranges over Qwen and Gemma and all six test periods (Table~\ref{tab:main}). For reference, the hosted frontier model running pipeline (c) scores .92--.93 on its 600 examples per period (Table~\ref{tab:frontier}).}
\label{fig:method}
\end{figure}

We compare three ways of fine-tuning the same small backbone on the same data (Section~\ref{sec:recipes}), combine several readers into an ensemble with an optional agreement filter (Section~\ref{sec:ensemble}), and place the results against a frontier reference (Section~\ref{sec:frontier}) and a hand-written pixel parser (Section~\ref{sec:parser}).
Figure~\ref{fig:method} shows the three recipes and Table~\ref{tab:recipes} gives their details.

\subsection{Three supervision targets for one backbone}\label{sec:recipes}

The three recipes share the backbone, the training sessions, the charts, the LoRA settings and the 226-step budget.
They differ in what the model is asked to output and in everything that follows from it: prompt, loss, decoding, how the label is decided and how the checkpoint is chosen (Table~\ref{tab:recipes}).
We therefore compare complete recipes; the executor ablation in Section~\ref{sec:res-h1} separates the training target from the code that applies the rule.

\begin{table}[t]
\centering
\caption{The three fine-tuning recipes. All three use the same backbone, the same 2018--2019 training sessions, the same charts (with opening-range lines), LoRA rank 16, and 226 optimiser steps; they differ in what the model is asked to output and in what follows from it (prompt, loss, decoding, executor and checkpoint selection, rows below).}
\label{tab:recipes}
\small
\begin{tabularx}{\linewidth}{@{}l>{\raggedright\arraybackslash}X>{\raggedright\arraybackslash}X>{\raggedright\arraybackslash}X@{}}
\toprule
 & \textbf{Direct} & \textbf{Rule in prompt} & \textbf{Measure, then decide (reader)} \\
\midrule
Prompt & three charts, line legend, task question with lettered options & as direct, plus the decision time, the 16 definitions and the full rule in words & three charts, line legend, the 16 definitions \\
Output & one option letter & one option letter & 16 lines, one signed number each, one decimal \\
Loss & class-weighted cross-entropy over the option letters & as direct & token cross-entropy on the 16 lines \\
Decision & highest-probability letter & highest-probability letter & the labelling rule, run in code on the parsed numbers \\
Tasks per model & one (setup) & one (setup) & all four from one generation \\
Checkpoint chosen on & setup macro-F1, all 2,724 validation examples, every 15 steps & as direct & setup macro-F1 of the rule on the read numbers, 300 validation examples, every 20 steps \\
\bottomrule
\end{tabularx}
\end{table}

\paragraph{Direct.}
The model sees the three charts and a short legend of the drawn lines, followed by the task question and its lettered options (for the setup task: failed breakout, breakout, pullback in a trend, none).
We read the probabilities of the option letters from the output head in 32-bit precision and predict the most probable letter.
Training minimises cross-entropy over the letters with class weights proportional to the inverse training share of each class (mean weight 1), so the rare setups are not ignored.
This matches the closest financial work, which trains image classifiers to output strategy labels directly from charts \citep{cohen2020trading}.

\paragraph{Rule in prompt.}
Identical to direct, except that the prompt also gives the decision time, the definitions of the 16 measurements and the complete setup rule in words, with every threshold and the order of precedence.
The strings are the same ones the frontier model receives in its rule-stated arms (Section~\ref{sec:frontier}).
The recipe tests whether a small model can learn to apply a rule it is told, rather than having code apply it.

\paragraph{Measure, then decide (reader).}
The model sees the same charts and legend and is asked to write the 16 measurements of Section~\ref{sec:benchmark}, each on its own line as the signed distance from the current price in units of the average five-minute bar range, to one decimal.
The training target is the true measurements rounded to one decimal, and the loss covers only the answer tokens.
At test time we decode greedily (at most 200 new tokens), parse the 16 lines with a regular expression, and apply the labelling rule of Appendix~\ref{app:rules} in code.
One generation therefore answers all four tasks, gives the side of the trade (Section~\ref{sec:ensemble}), and can be reused for new rules without retraining.
If any of the 16 values is missing, every task falls back to its default label (Section~\ref{sec:benchmark}).

The rule is never learned: the executor is the code that generated the 2022--2026 labels and reproduces the 2018--2021 labels exactly, so the reader's only job is to measure.

\subsection{Backbones and training}\label{sec:training}

We fine-tune three open VLMs: Qwen3.5-9B \citep{qwen2026qwen35}, Gemma-4-12B-it \citep{gemma2026gemma4} and Phi-4-reasoning-vision-15B \citep{aneja2026phi4rv}, the last added after the main experiments (Section~\ref{sec:prereg}).
All three run in non-thinking mode in every recipe. Phi-4 is loaded at a pinned revision with the library version its model card requires.
We attach LoRA adapters \citep{hu2022lora} of rank 16 ($\alpha=32$, dropout .05) to the attention and MLP projections of the language model; the vision encoder is frozen.
Training uses AdamW (learning rate $5\times10^{-5}$, no weight decay), a five-step warm-up followed by cosine decay, gradient clipping at 1.0, and bfloat16 weights.
Each optimiser step averages the loss over all 12 decision times of 8 training sessions (96 examples); four passes over the 452 training sessions give 226 steps for every recipe and backbone.
Charts are resized to 640 pixels wide before the processor sees them.
The checkpoint is chosen on 2020 validation data as listed in Table~\ref{tab:recipes}; the direct and rule-in-prompt models are therefore selected on nine times more validation examples than the readers (2,724 against 300).
We used 2021 iteratively during development; each frozen configuration was then scored once on each later test period (Section~\ref{sec:benchmark}), apart from the holdout rerun with a retrained reader disclosed in Section~\ref{sec:prereg}.

Besides the seed-0 reader for each of Qwen and Gemma, we train two variants with no other change: a second seed (seed 1) and the charts at their native width of 1000 pixels.
These six readers form the ensemble below.
For the direct recipe we also train seed 1 of both backbones, to check that the gap between recipes is not a seed effect.
The untrained backbones are scored zero-shot with each recipe's prompt, letter probabilities for direct and rule-in-prompt, and parsed numbers for the reader.

\subsection{Ensemble and selective prediction}\label{sec:ensemble}

A single reader with the rule in code is the method; the two additions below are optional.
We report three systems and use these names throughout:
\begin{itemize}
  \item \textbf{single reader}: one fine-tuned model, with the rule applied in code to its 16 numbers;
  \item \textbf{primary ensemble}: the median of the six readers' numbers on 2021--2024, and of the five readers whose weights existed when the held-out periods were opened on 2025--2026, with the rule applied once to the medians;
  \item \textbf{six-reader ensemble}: the median of six readers in every period, with a retrained sixth member on 2025--2026; it is the primary ensemble on 2021--2024, a secondary system on the held-out periods, and the basis of the unanimity filter.
\end{itemize}

\paragraph{Median ensemble.}
The ensemble takes the element-wise median of each of the 16 measurements over the readers whose output parsed completely, and applies the rule once to the medians.
The candidate member sets were fixed before any candidate was scored: each of the six readers alone, the three Qwen readers, the three Gemma readers, and all six.
The candidate with the highest setup macro-F1 on 600 validation examples from 2020, disjoint from the 300 used to pick checkpoints, was the median of all six; a later check on the whole 2020 year made the same choice (.832 for six readers, against .820 for five and .816 for the best single reader).
No test period was used to choose the ensemble.
For the two held-out periods the primary system is the median of the five readers whose weights existed when the holdout was opened; Section~\ref{sec:prereg} gives the reason and the dates.

\paragraph{Direction.}
Each branch of the setup rule is one-sided: a breakout above the opening-range high is long, a failed breakout below the lower level is long, and so on (Appendix~\ref{app:rules}).
Running the rule on the measurements therefore gives the side as well as the setup, with no further model call.
The direct classifier we evaluate predicts the setup alone; giving the side as well would need a seven-class target and another fine-tune, whereas the measurements give setup and side from one generation.

\paragraph{Agreement filter.}
For selective prediction we run the rule on each reader's measurements separately and emit the ensemble's signal (the rule on the median measurements) only if at least $k$ of the six readers' own signals are identical to it in setup and side. If the readers agree with each other but the median gives a different signal, nothing is emitted; with $k=6$ this happens on 1 of the 3,600 frontier examples.
We chose $k$ on the 2020 validation year as the smallest value whose signal precision reached 90\%; this gave $k=6$ (unanimity), which we then froze for all test periods.
Precision is the share of emitted signals with the correct setup and side; recall is the share of examples with a true setup that receive a correct signal.

\subsection{Frontier reference}\label{sec:frontier}

\begin{table}[t]
\centering
\caption{Frontier reference arms (gpt-6.2-sol). All arms use the 600-example subsets of Section~\ref{sec:benchmark}; the first five ran on 2021--2022 only, the last two on every test period.}
\label{tab:arms}
\small
\begin{tabularx}{\linewidth}{@{}l>{\raggedright\arraybackslash}X>{\raggedright\arraybackslash}X l@{}}
\toprule
\textbf{Arm} & \textbf{Input} & \textbf{Output and decision} & \textbf{Effort} \\
\midrule
Direct & charts, four task questions with lettered options & one letter per task & default \\
Direct, highest effort & as direct & as direct & highest \\
Own numbers, model decides & text only: its own 16 read values, decision time, definitions, the four questions & one letter per task & default \\
True numbers, model decides & as above, with the true values & one letter per task & default \\
Rule stated, true numbers & text only: true values, time, definitions, the full rule in words & one letter per task & default \\
Rule stated, from the charts & charts, time, definitions, the full rule in words & one letter per task & default \\
Read, then code & charts and the reader prompt & 16 numbers; our rule in code & default \\
\bottomrule
\end{tabularx}
\end{table}

As an external reference we use gpt-6.2-sol, a proprietary model whose size is not disclosed, accessed through the Codex app server with a ChatGPT account (Table~\ref{tab:arms}).
It is not an option in our deployment setting, because the charts would leave the firm; we use it to show how far a much stronger model gets with the same inputs, and to separate the contributions of reading and of knowing the rule.
Every example is sent in a fresh conversation with a short system instruction to use only the attached images and reply with JSON, a strict output schema, a read-only sandbox, no tools and no network access.
The images are sent at their rendered resolution, larger than the 640 pixels our main readers see.
The read-then-code arm uses the same prompt as our readers and the same output parsing and rule, so it is the like-for-like comparison for our ensemble; the rule-stated arms use the same rule text as our rule-in-prompt fine-tune.
The model decides its own reasoning length; we report the tokens it used (Section~\ref{sec:results}).
Requests that never completed (at most 6 of 600 in any period) receive the fallback labels, as unparsed outputs do for our models.
Prompts and output schemas are fixed in our code; a 24-example pilot was used only to fix the transport (image paths) and was not used to change any prompt toward accuracy.

\subsection{Pixel parser}\label{sec:parser}
To ask whether a VLM is needed at all, we also wrote a classical parser, with no learned vision model, that measures the same 16 values from the pixels.
It knows our renderer: the colours and line styles, which lines appear on which chart, and the panel layout.
It takes the unit from the mean pixel height of the last 14 five-minute candles, aligns the scales of the three charts through candles that cover the same time span, finds each level line by its colour and style, and reads the recent closes, highs and lows from the one-minute candles.
A linear correction per measurement is fitted on the 2018--2019 training sessions only; the output is rounded to one decimal and passed to the same rule.
On new chart styles we score it as built and again after telling it the new style: the colours and background and, for the three matplotlib styles, the figure geometry.

\subsection{Robustness probes}\label{sec:probes}

\paragraph{Style shift.}
We re-render the 10:00, 12:00 and 14:00 decision points of every 2021 session (699 examples) in five styles never seen in training: new colours, a dark background, a changed layout, and two Plotly renderings (light and dark) with that library's default palette.
The readers' prompt names each line and its colour in words, and for each style we change those words to the new colours; nothing else is changed. For the Plotly styles we also run a version of the prompt with no colour words.
The frozen readers and the ensemble are scored on each style against the same 699 examples in the training style.

\paragraph{New rules.}
We define 13 rules that the readers were never trained for, five simple rules that threshold one quantity (some computed from two to five measurements) and eight that combine several conditions, and apply them in code to the measurements the frozen readers already produced; the truth is each rule on the true measurements.
A direct classifier would need new labels and a new fine-tune for each.

\paragraph{Latency.}
We log the wall-clock time per example during inference: one reader on one H100 GPU at batch size 1 with greedy decoding, and, for the frontier model, the time from sending a request to receiving its answer.

\section{Results}\label{sec:results}

All numbers are setup macro-F1 unless stated, with 95\% session-block bootstrap intervals (Section~\ref{sec:benchmark}).
2021 is the development year, 2022 the sealed test, 2023--2024 further test years, and 2025 and early 2026 the held-out periods (marked $\dagger$).
On the held-out periods the primary ensemble is the median of five readers fixed before they were opened; the six-reader ensemble, whose sixth member was retrained afterwards, is reported as secondary (Sections~\ref{sec:ensemble} and~\ref{sec:prereg}).
The section follows the order of the argument: training to measure beats training to decide (Section~\ref{sec:res-h1}); the result comes close to a much stronger model (Section~\ref{sec:res-frontier}); that model's ablation shows the rule, not reading, is the hard part (Section~\ref{sec:res-h2}); an exploratory diagnostic ties setup accuracy to threshold comparisons rather than to average error (Section~\ref{sec:res-h3}); the gain is stable (Section~\ref{sec:res-h4}); a hand-written parser reads our own charts as well, but not new styles (Section~\ref{sec:res-parser}); and the readers are usable (Section~\ref{sec:res-h5}).

\subsection{Measuring beats predicting the label (RQ1)}\label{sec:res-h1}

\begin{table}[t]
\centering
\caption{Setup macro-F1 on every example of each test period. Zero-shot arms were run on 2021--2022 only; the range is over the three backbones. Fine-tuned models: 226 steps on 2018--2019, checkpoint chosen on 2020. Bold: best learned system in each column; $^\ast$: the planned ensemble for that period. Intervals for the main rows are in Table~\ref{tab:gaps} and Appendix~\ref{app:extra}; their half-width is .02--.03 for full years and .03--.05 for early 2026.}
\label{tab:main}
\small
\begin{tabular}{@{}llcccccc@{}}
\toprule
 & & 2021 & 2022 & 2023 & 2024 & 2025$\dagger$ & 2026$\dagger$ \\
\midrule
\multicolumn{2}{@{}l}{\emph{Zero-shot}} \\
 & direct & .07--.10 & .08--.11 & -- & -- & -- & -- \\
 & rule in prompt & .15--.20 & .15--.20 & -- & -- & -- & -- \\
 & reader + code & .20--.22 & .20--.22 & -- & -- & -- & -- \\
\midrule
\multicolumn{2}{@{}l}{\emph{Fine-tuned, direct}} \\
 & Qwen3.5-9B & .576 & .559 & .563 & .588 & .594 & .571 \\
 & Gemma-4-12B & .422 & .402 & .404 & .403 & .416 & .371 \\
 & Phi-4-15B & .299 & .285 & .294 & .287 & .286 & .324 \\
\multicolumn{2}{@{}l}{\emph{Fine-tuned, rule in prompt}} \\
 & Qwen3.5-9B & .486 & .471 & .492 & .490 & .507 & .487 \\
 & Gemma-4-12B & .389 & .382 & .378 & .375 & .391 & .393 \\
\multicolumn{2}{@{}l}{\emph{Fine-tuned, measure then decide (reader + code)}} \\
 & Qwen3.5-9B & .784 & .789 & .782 & .796 & .799 & .805 \\
 & Gemma-4-12B & .810 & .811 & .800 & .803 & .787 & .788 \\
 & Phi-4-15B & .572 & .573 & .572 & .585 & .560 & .544 \\
 & best single reader (Qwen, 1000 px) & .817 & .821 & .821 & .815 & .826 & .815 \\
 & median of five readers & .827 & .834 & .826 & .822 & .817$^\ast$ & .815$^\ast$ \\
 & median of six readers & \textbf{.837}$^\ast$ & \textbf{.847}$^\ast$ & \textbf{.846}$^\ast$ & \textbf{.836}$^\ast$ & \textbf{.833} & \textbf{.822} \\
\bottomrule
\end{tabular}
\end{table}

\begin{table}[t]
\centering
\caption{Paired differences in setup macro-F1 on every example of each period, with 95\% session-block intervals below each value. Bold: the interval excludes zero; limits that would round to zero are shown with more decimals, and $\approx 0$ marks a difference that rounds to zero at three decimals. Intervals are pointwise. ``Ensemble'' is the planned system for the period (six readers on 2021--2024, five on 2025--2026).}
\label{tab:gaps}
\small
\begin{tabular}{@{}lcccccc@{}}
\toprule
 & 2021 & 2022 & 2023 & 2024 & 2025$\dagger$ & 2026$\dagger$ \\
\midrule
\multicolumn{7}{@{}l}{\emph{Reader minus direct}} \\
Qwen & $\mathbf{+0.207}$ & $\mathbf{+0.230}$ & $\mathbf{+0.219}$ & $\mathbf{+0.208}$ & $\mathbf{+0.205}$ & $\mathbf{+0.234}$ \\
 & {\scriptsize[.18, .24]} & {\scriptsize[.20, .26]} & {\scriptsize[.18, .25]} & {\scriptsize[.17, .24]} & {\scriptsize[.17, .24]} & {\scriptsize[.18, .29]} \\[2pt]
Gemma & $\mathbf{+0.388}$ & $\mathbf{+0.409}$ & $\mathbf{+0.396}$ & $\mathbf{+0.401}$ & $\mathbf{+0.371}$ & $\mathbf{+0.417}$ \\
 & {\scriptsize[.36, .41]} & {\scriptsize[.38, .43]} & {\scriptsize[.37, .42]} & {\scriptsize[.37, .43]} & {\scriptsize[.34, .40]} & {\scriptsize[.37, .47]} \\[2pt]
Phi-4 & $\mathbf{+0.273}$ & $\mathbf{+0.287}$ & $\mathbf{+0.279}$ & $\mathbf{+0.298}$ & $\mathbf{+0.274}$ & $\mathbf{+0.219}$ \\
 & {\scriptsize[.24, .30]} & {\scriptsize[.26, .32]} & {\scriptsize[.25, .31]} & {\scriptsize[.27, .33]} & {\scriptsize[.24, .30]} & {\scriptsize[.16, .28]} \\[2pt]
\midrule
\multicolumn{7}{@{}l}{\emph{Rule in prompt minus direct}} \\
Qwen & $\mathbf{-0.090}$ & $\mathbf{-0.089}$ & $\mathbf{-0.072}$ & $\mathbf{-0.097}$ & $\mathbf{-0.087}$ & $\mathbf{-0.084}$ \\
 & {\scriptsize[$-0.12$, $-0.06$]} & {\scriptsize[$-0.12$, $-0.06$]} & {\scriptsize[$-0.10$, $-0.04$]} & {\scriptsize[$-0.12$, $-0.07$]} & {\scriptsize[$-0.11$, $-0.06$]} & {\scriptsize[$-0.14$, $-0.03$]} \\[2pt]
Gemma & $\mathbf{-0.033}$ & $\mathbf{-0.020}$ & $\mathbf{-0.026}$ & $\mathbf{-0.028}$ & $\mathbf{-0.025}$ & $+0.022$ \\
 & {\scriptsize[$-0.05$, $-0.01$]} & {\scriptsize[$-0.04$, $-0.0012$]} & {\scriptsize[$-0.05$, $-0.0004$]} & {\scriptsize[$-0.05$, $-0.0041$]} & {\scriptsize[$-0.05$, $-0.0022$]} & {\scriptsize[$-0.01$, .06]} \\[2pt]
\midrule
\multicolumn{7}{@{}l}{\emph{Ensemble minus best single reader}} \\
 & $\mathbf{+0.019}$ & $\mathbf{+0.025}$ & $\mathbf{+0.025}$ & $\mathbf{+0.020}$ & $-0.009$ & $\approx 0$ \\
 & {\scriptsize[.001, .04]} & {\scriptsize[.01, .04]} & {\scriptsize[.01, .04]} & {\scriptsize[.01, .04]} & {\scriptsize[$-0.03$, .01]} & {\scriptsize[$-0.04$, .04]} \\[2pt]
\bottomrule
\end{tabular}
\end{table}

\paragraph{Main comparison.}
One paired comparison shows the main result.
On the sealed 2022 test, Qwen3.5-9B fine-tuned to predict the setup letter scores .559; the same backbone, fine-tuned on the same data for the same number of steps to write the 16 measurements, with the rule in code, scores .789, a paired gain of $+0.230$ [.20, .26].
Table~\ref{tab:main} gives every system on every period and Table~\ref{tab:gaps} the paired differences.
Untrained, no recipe works: the backbones score .07--.22, below the .25 of a class-frequency guesser, and the zero-shot Qwen and Gemma readers return all 16 values on only 10--19\% of charts.
Fine-tuned to predict the label, they reach .29--.59.
Fine-tuned to measure, with the rule applied in code, the same backbones on the same data and steps reach .78--.81 (Qwen and Gemma) and .54--.59 (Phi-4).
The gain over direct prediction is $+0.21$ to $+0.23$ for Qwen, $+0.37$ to $+0.42$ for Gemma and $+0.22$ to $+0.30$ for Phi-4, and its interval excludes zero for every backbone in every period, including both held-out periods.
The recipes share data, backbone and step budget; the direct models' checkpoints were chosen on nine times more validation examples than the readers' (Section~\ref{sec:training}). The executor ablation below separates the executor from the training target.

\paragraph{Telling the model the rule does not help.}
Adding the full rule in words to the fine-tuning prompt gives a lower setup macro-F1 than plain direct prediction in 11 of the 12 Qwen and Gemma cells; the interval excludes zero in 11, and the exception (Gemma, early 2026, $+0.022$) is not significant.
The readers beat the rule-in-prompt models by $+0.29$ to $+0.32$ (Qwen) and $+0.40$ to $+0.43$ (Gemma).
Zero-shot, stating the rule raises setup macro-F1 from .07--.11 to .15--.20, still below the .25 guessing reference; it is after fine-tuning that it hurts.
Fine-tuned on the same 5,424 examples, Qwen and Gemma score lower with the rule as text in 11 of 12 cells, and .78--.81 when trained to measure.

\paragraph{Why it works: code decides better than the model, from the same numbers.}
Measuring could win only because numbers are an easier training target than letters. One test separates the target from the decision step.
An earlier pair of readers, trained for two epochs to write the 16 numbers and then their own answer letter for each task, separates the two ingredients within one generation.
On the sealed 2022 test, applying the rule in code to the numbers gives setup .640 (Qwen) and .471 (Gemma), while the same generation's own letters give .270 and .350.
So the gain is not only that measurement is an easier target: once the numbers are written, the model's own decision from them is far worse than code's.
On the threshold tasks the gap is small or reversed (Gemma VWAP: own .710, code .529), which is where a single threshold on one measurement decides the label.
This test covers two earlier checkpoints on one period, and its benefit varies by task; it is largest on setup, where several comparisons must all come out right.

\paragraph{Ensemble.}
The six-reader ensemble adds $+0.019$ to $+0.025$ over the best single reader on 2021--2024, with intervals above zero.
On the held-out periods the five-reader primary ensemble does not beat the best single reader ($-0.009$ and $\approx 0$); the six-reader ensemble adds $+0.007$ in both periods, not significant.
We therefore credit the held-out periods to the readers rather than to ensembling: for setup accuracy a single reader carries the result, and the ensemble's clearer use is the unanimity filter (Section~\ref{sec:res-h5}).

\paragraph{Other tasks.}
The primary ensemble scores .91--.93 on regime, .88--.91 on VWAP position and .94--.96 on previous-day position in every period (Appendix~\ref{app:extra}).

\emph{Takeaway.} With the same backbone, data and steps, training the model to measure and letting code decide beats training it to decide, for every backbone in every period, and telling it the rule in words does not close the gap.

\subsection{How close to the frontier model}\label{sec:res-frontier}

\begin{table}[t]
\centering
\caption{The primary ensemble and the frontier model on the same 600 examples per period (six readers on 2021--2024, five on 2025--2026). Bold: best in each column. Ratios are of setup macro-F1, with 95\% paired session-block intervals.}
\label{tab:frontier}
\small
\setlength{\tabcolsep}{4pt}
\begin{tabular}{@{}lcccccc@{}}
\toprule
 & 2021 & 2022 & 2023 & 2024 & 2025$\dagger$ & 2026$\dagger$ \\
\midrule
Ensemble (ours) & .839 & .856 & .824 & .843 & .815 & .805 \\
gpt-6.2-sol, read then code & .926 & .930 & .916 & .931 & .934 & \textbf{.922} \\
gpt-6.2-sol, rule stated, from the charts & \textbf{.951} & \textbf{.964} & \textbf{.930} & \textbf{.940} & \textbf{.945} & .913 \\
\midrule
Ours / read then code & 90.6\% & 92.0\% & 89.9\% & 90.6\% & 87.3\% & 87.4\% \\
 & {\scriptsize[86.8, 94.4]} & {\scriptsize[87.8, 95.9]} & {\scriptsize[84.9, 94.6]} & {\scriptsize[86.7, 94.6]} & {\scriptsize[83.2, 90.6]} & {\scriptsize[83.4, 91.1]} \\
Ours / rule stated & 88.2\% & 88.8\% & 88.6\% & 89.7\% & 86.3\% & 88.2\% \\
\bottomrule
\end{tabular}
\end{table}

Measuring beats deciding, but how good is the result in absolute terms? We compare it with a much stronger model that cannot run on premises.
On the frontier model's 600 examples per period, the primary ensemble reaches 87--92\% of gpt-6.2-sol running the same read-then-code pipeline and 86--90\% of the frontier model with the rule stated in its prompt (Table~\ref{tab:frontier}).
In the same read-then-code pipeline, the frontier model stays ahead of our ensemble by .07--.12 on setup in every period.
On the held-out periods the six-reader secondary system gives 88.0\% and 88.2\%, and the five-reader system gives 87.6--92.1\% on 2021--2024.

The gap is largest on setup.
On the same examples the ensemble ties the frontier on regime in 2021--2024 (differences $-0.013$ to $+0.007$, all intervals include zero) and trails it by .02--.04 on the held-out periods; it is ahead on VWAP position in every period ($+0.007$ to $+0.047$ for the six-reader system, with pointwise intervals excluding zero in four periods (in 2026 the lower limit is $+0.0001$); $+0.019$ and $+0.014$, not significant, for the five-reader system on the held-out periods); and it trails on previous-day position by .01--.06, where the frontier model scores .99--1.00.
The previous day's levels are the farthest from the current price and often lie off the 5- and 1-minute charts, which is where our readers' errors are largest (Section~\ref{sec:res-h3}).
So the gap to the frontier model is mostly a setup gap; the next two subsections ask where it comes from.

\paragraph{Subset and blocking checks.}
The frontier subset stops before the last 31--36 sessions of each full year and the last eight of early 2026 (Section~\ref{sec:benchmark}).
On those unsampled sessions the ensemble's setup macro-F1 differs from its score on the sampled sessions by $-0.08$ to $+0.06$, with every interval including zero, and it is equal or higher on the unsampled sessions in five of six periods; we find no sign that the subset flatters our ensemble (the frontier model was not run on these sessions).
Re-computing the main intervals with calendar-week blocks instead of session blocks changes their end points by at most .008 for full-period macro-F1, 1.0 percentage point for the ratios in Table~\ref{tab:frontier}, and .012 for the reader-minus-direct gaps (2023--2026, where the direct models' outputs are stored with the readers'); no conclusion changes.

\subsection{Why measuring works: the rule, not perception (RQ2)}\label{sec:res-h2}

\begin{table}[t]
\centering
\caption{Frontier ablation on 600 examples per year: what the model receives, setup macro-F1 [95\% interval], mean output tokens and median seconds per request (2021). Bold: arms above .90; every one of them is given the rule, either in words or in code.}
\label{tab:ladder}
\small
\begin{tabular}{@{}lccrr@{}}
\toprule
Arm & 2021 & 2022 & tokens & s \\
\midrule
Direct (charts, task questions) & .535 {\scriptsize[.48, .58]} & .495 {\scriptsize[.45, .55]} & 175 & 5.4 \\
Direct, highest reasoning effort & .529 {\scriptsize[.47, .58]} & .496 {\scriptsize[.45, .55]} & 442 & 7.5 \\
Own read numbers, model decides & .546 {\scriptsize[.48, .61]} & .493 {\scriptsize[.43, .55]} & 100 & 4.8 \\
True numbers, model decides & .551 {\scriptsize[.49, .61]} & .528 {\scriptsize[.48, .58]} & 98 & 4.8 \\
\midrule
Rule stated, true numbers & \textbf{.969} {\scriptsize[.95, .99]} & \textbf{.968} {\scriptsize[.95, .98]} & 70 & 5.0 \\
Rule stated, from the charts & \textbf{.951} {\scriptsize[.92, .98]} & \textbf{.964} {\scriptsize[.95, .98]} & 304 & 8.3 \\
Read, then our code & \textbf{.926} {\scriptsize[.89, .96]} & \textbf{.930} {\scriptsize[.90, .95]} & 3{,}041 & 42.1 \\
\bottomrule
\end{tabular}
\end{table}

Why does handing the rule to code help so much? The frontier model lets us vary one input at a time.
Table~\ref{tab:ladder} crosses what the frontier model is told.
Without the rule it scores .49--.55 whatever it is given: the charts, the charts with roughly two and a half times as many output tokens, its own measurements, or the true measurements.
With the rule stated it scores .95--.97, from the charts or from the true numbers; on the true numbers this equals the rule run by code on the same rounded inputs (.969 and .968).
For this model, then, perception is not the bottleneck: perfect measurements add at most .03 without the rule, while the rule adds more than .40.
The frontier model can follow a written rule; fine-tuned Qwen and Gemma score lower with it in their prompt than with plain direct prediction in 11 of 12 cells (Section~\ref{sec:res-h1}), so we let code follow it for them.

\emph{Takeaway.} For the frontier model the rule, not reading, is the hard part; for our readers code supplies the rule, which leaves reading as their only job.

\subsection{What predicts a reader's accuracy (RQ3)}\label{sec:res-h3}

\begin{table}[t]
\centering
\caption{Mean absolute reading error, setup macro-F1, the macro-F1 that independent Gaussian noise of the same per-measurement size predicts (every trained reader returned all 16 values on all 2,796 examples, so the simulation uses the same examples), and the share of examples on which all 18 comparisons in the setup rule come out as on the true numbers. 2021; readers trained for 57, 113 and 226 steps; F1 and error on all 2,796 examples (frontier: 600), comparison share on the 600; on the 600 alone, F1 orders the rows the same way (Section~\ref{sec:res-h3}). Noise model and the 18 comparisons: Appendix~\ref{app:defs}.}
\label{tab:mech}
\small
\begin{tabular}{@{}lrrcccc@{}}
\toprule
Reader & steps & error (ATR) & setup F1 & noise-predicted F1 & all 18 right \\
\midrule
Qwen3.5-9B & 57 & 1.52 & .444 & .333 & .392 \\
 & 113 & 0.90 & .671 & .409 & .620 \\
 & 226 & 0.61 & .784 & .474 & .725 \\
Gemma-4-12B & 57 & 1.56 & .479 & .330 & .467 \\
 & 113 & 1.13 & .639 & .369 & .582 \\
 & 226 & 0.76 & .810 & .430 & .755 \\
gpt-6.2-sol (read) & -- & 0.90 & .926 & .413 & .897 \\
\bottomrule
\end{tabular}
\end{table}

\begin{table}[t]
\centering
\caption{Number extraction: mean absolute reading error per measurement, in ATR units (lower is better). Ours: the planned ensemble (median of the readers' values). Ranges are over the six test periods; left, every example; right, the frontier model's 600 examples per period, where both systems read the same charts; our ensemble returned all 16 values on 600 of 600 in every period, the frontier model on 594--600, and errors are averaged over the examples both returned. Bold: lower error on the same examples.}
\label{tab:fields}
\small
\begin{tabular}{@{}lccc@{}}
\toprule
 & Ours, every example & Ours, 600 examples & gpt-6.2-sol, 600 examples \\
\midrule
VWAP & .38--.56 & \textbf{.38--.53} & .53--.78 \\
today's open & .68--1.30 & \textbf{.67--1.29} & .94--1.85 \\
previous day's high, low & 1.46--2.19 & \textbf{1.47--2.11} & 1.77--2.69 \\
opening-range high, low & .72--1.14 & \textbf{.71--1.13} & .93--1.58 \\
today's high, low & .75--1.12 & \textbf{.71--1.13} & .87--1.51 \\
closes, previous 9 bars & .12--.14 & \textbf{.12--.14} & .13--.17 \\
closes, previous 14 bars & .14--.16 & \textbf{.14--.16} & .16--.22 \\
low, high of last 15 bars & .15--.17 & \textbf{.15--.18} & .20--.27 \\
low, high of last 30 bars & .20--.23 & \textbf{.20--.23} & .29--.40 \\
\midrule
all 16 & .51--.76 & \textbf{.51--.75} & .64--1.02 \\
\bottomrule
\end{tabular}
\end{table}

If reading is the readers' only job, the better reader should win. It does not, and this subsection asks why.

\paragraph{Our ensemble measures more accurately than the frontier model.}
On the same charts, the ensemble's reading error is lower than the frontier model's for every group of measurements in every period, tied only on the nine-bar closes in 2023--2025 (Table~\ref{tab:fields}); over all 16 values it is .51--.75 against .64--1.02 ATR.
Both systems are most accurate on the recent one-minute path (.12--.40) and least accurate on the previous day's levels (1.5--2.7), which are the farthest from the current price and often lie off the 5- and 1-minute charts.
Yet the frontier model scores higher on setup.
A lower average error therefore does not guarantee a higher macro-F1, the link that H3 tests.

\paragraph{An example.}
The held-out example of Table~\ref{tab:example2026} (Appendix~\ref{app:examples}) shows, for the regime task, why average error misleads.
The regime rule calls an up-trend when price is at least 3 ATR above today's open (and in the top quarter of the day's range).
Price is 2.89 ATR above the open, so the true regime is range; our primary ensemble reads 3.20, an error of only 0.31, and calls an up-trend (the frontier model, reading 5.10, makes the same mistake).
On the same example our ensemble misreads the previous day's low by 2.1 ATR ($-6.50$ against $-4.38$), and no label changes, because no comparison involving that level is close.
A small error next to a threshold flips a label; a large error far from every threshold does not.
The setup evidence follows.

\paragraph{H3 (planned) fails.}
If reading errors were independent Gaussian noise, calibrated separately for each measurement to the observed mean absolute error, every reader in Table~\ref{tab:mech} would score far lower than it does: the noise model under-predicts the trained readers by .11--.38 and the frontier model by .51.
The frontier model has a larger mean error than our longest-trained readers (0.90 against 0.61 and 0.76 ATR) yet a higher macro-F1.
Observed errors are small for levels near the current price (.12--.22 ATR for the recent closes) and large for distant ones (2.3--3.5 ATR for the previous day's low; 2021, the 226-step readers and the frontier model), and a distant level rarely changes a comparison; this pattern does not by itself show that the errors are dependent.

\paragraph{H3$'$ (exploratory) holds on these readers.}
The share of examples on which all 18 comparisons of the setup rule come out as they would on the true numbers orders the seven readers exactly as their setup macro-F1 does, also when F1 is computed on the same 600 examples (.926, .808, .791, .685, .637, .477, .422; every output complete).
The same holds between our ensemble and the frontier model in every period: on the 600 examples the frontier model gets all 18 comparisons right on .89--.92 of examples and our ensemble on .74--.81, and every paired interval of the difference excludes zero.
A wrong comparison changes the setup about half the time for both systems: pooled over the six periods, 47\% of our ensemble's examples with a wrong comparison still get the right setup, and 44\% of the frontier model's (per-period counts and paired intervals in Table~\ref{tab:predicates}); so the gap in setup errors (408 against 186 examples) follows the gap in examples with a wrong comparison (774 against 332).
Mean balanced accuracy per comparison is .989 for the frontier model and .968--.975 for our 226-step readers; what separates them is getting every comparison right on the same example.
We formulated this account after H3 failed and have not tested it on a separate set.

\emph{Takeaway.} In this exploratory diagnostic, getting every threshold comparison right on the same example, not average reading error, tracked setup accuracy, and the frontier model did so on more examples.

\subsection{Stability (RQ4)}\label{sec:res-h4}

A method that wins on one year, one seed or one chart style would be of little use. We vary each in turn.

\paragraph{Periods, seeds and resolution.}
The reader-minus-direct gap is positive with an interval above zero for all three backbones in all six periods (Table~\ref{tab:gaps}).
With a second training seed on 2021 it is $+0.208$ for Qwen (seed 0: $+0.207$) and $+0.376$ for Gemma ($+0.388$); the reader itself moves by .014 (Qwen) and .030 (Gemma) between seeds.
Training on the charts at their native 1000-pixel width helps Qwen ($+0.034$ [.012, .053]), whose processor keeps the extra detail, and hurts Gemma ($-0.031$ [$-0.049$, $-0.015$]), whose processor resizes every image to a fixed size; the Gemma loss equals its seed spread.

\paragraph{Third backbone.}
Phi-4-reasoning-vision-15B, added after the main experiments and scored once per period, shows the same ordering (direct .29--.32, reader .54--.59, gap $+0.22$ to $+0.30$), but its readers are .21--.26 below Qwen's, although it is the largest of the three.
Its zero-shot reader already returns all 16 values on every chart (.20 setup macro-F1), so the gap is in reading accuracy, not in following the format.

\begin{table}[t]
\centering
\caption{Style shift: the 10:00, 12:00 and 14:00 decision points of every 2021 session (699 examples) re-rendered in styles never seen in training. Setup macro-F1 [95\% interval]; change is paired against the same 699 examples in the training style; an upper limit that would round to zero is shown to three decimals. Bold: the better of the ensemble and the best single reader (Qwen, 1000 px) in each row. The five-reader ensemble is used because one seed-1 reader's weights were no longer available when these were run.}
\label{tab:style}
\small
\begin{tabular}{@{}lccc@{}}
\toprule
Style & Five-reader ensemble & change & best single reader \\
\midrule
training style & \textbf{.854} {\scriptsize[.82, .88]} & -- & \textbf{.854} \\
new colours & .845 {\scriptsize[.81, .88]} & $-0.009$ {\scriptsize[$-0.03$, $+0.02$]} & \textbf{.846} \\
dark background & \textbf{.785} {\scriptsize[.75, .82]} & $-0.069$ {\scriptsize[$-0.10$, $-0.04$]} & .783 \\
new layout & \textbf{.824} {\scriptsize[.78, .86]} & $-0.029$ {\scriptsize[$-0.06$, $-0.001$]} & .794 \\
Plotly & \textbf{.820} {\scriptsize[.78, .85]} & $-0.034$ {\scriptsize[$-0.06$, $-0.01$]} & .785 \\
Plotly, dark & \textbf{.802} {\scriptsize[.77, .84]} & $-0.052$ {\scriptsize[$-0.08$, $-0.03$]} & .786 \\
Plotly, no colour words & .794 {\scriptsize[.75, .83]} & $-0.059$ {\scriptsize[$-0.09$, $-0.03$]} & \textbf{.796} \\
Plotly dark, no colour words & \textbf{.804} {\scriptsize[.76, .84]} & $-0.050$ {\scriptsize[$-0.08$, $-0.02$]} & .785 \\
\bottomrule
\end{tabular}
\end{table}

\paragraph{New chart styles.}
On five renderings never seen in training, the frozen ensemble loses .01--.07 setup macro-F1 (Table~\ref{tab:style}); the largest loss is on a dark background.
Removing the colour words from the prompt costs at most a further .03.
The ensemble adds most on the new layout and on Plotly, where it beats the best single reader by .030 (new layout) and .035 (Plotly); on the dark background, the largest shift, the two are level (.785 against .783).
Apart from those colour words, the readers are given no information about the new styles.

\paragraph{New rules.}
Applied in code to the measurements the frozen readers already wrote, 13 rules they were never trained for score a mean macro-F1 of .904 (Qwen) and .902 (Gemma) on the sealed 2022 test: .917 and .911 for the five simple rules and .896 for the eight compositional ones (per-rule results in Appendix~\ref{app:extra}).
The rules were fixed before the sealed test was opened.
The weakest rule (.70--.71) compares the range of the last 30 minutes with the day's move, both of which accumulate reading error; the strongest (.98) compare price with lines drawn on the charts.
A direct classifier would need new labels and a new fine-tune per rule.

\emph{Takeaway.} The gain holds in every period and for both seeds, the readers carry over to new rules, and new chart styles cost .01--.07.

\subsection{Is a VLM needed? A hand-written parser}\label{sec:res-parser}

\begin{table}[t]
\centering
\caption{Our ensembles and the hand-written pixel parser, setup macro-F1. Top: every example of each period in the training style; the difference is six-reader ensemble minus parser, with its 95\% paired session-block interval; bold: the interval excludes zero. Bottom: the 699 restyled examples of Table~\ref{tab:style}, five-reader ensemble; ``told the new style'' means given its colours and background and, for the first three new styles, its geometry.}
\label{tab:parser}
\small
\setlength{\tabcolsep}{4pt}
\begin{tabular}{@{}lcccccc@{}}
\toprule
\emph{Training style} & 2021 & 2022 & 2023 & 2024 & 2025$\dagger$ & 2026$\dagger$ \\
\midrule
Primary ensemble & .837 & .847 & .846 & .836 & .817 & .815 \\
Six-reader ensemble & .837 & .847 & .846 & .836 & .833 & .822 \\
Pixel parser & .845 & .856 & .862 & .850 & .862 & .836 \\
Difference & $-0.009$ & $-0.009$ & $-0.016$ & $-0.014$ & $\mathbf{-0.029}$ & $-0.014$ \\
 & {\scriptsize[$-0.03$, .01]} & {\scriptsize[$-0.03$, .01]} & {\scriptsize[$-0.04$, .003]} & {\scriptsize[$-0.03$, .004]} & {\scriptsize[$-0.05$, $-0.01$]} & {\scriptsize[$-0.05$, .02]} \\
\midrule
\emph{Restyled, 2021} & training & new colours & dark & new layout & Plotly & Plotly, dark \\
\midrule
Five-reader ensemble & .854 & .845 & .785 & .824 & .820 & .802 \\
Pixel parser, as built & .795 & .192 & .197 & .558 & .275 & .224 \\
Pixel parser, told the new style & -- & .800 & .802 & .799 & .837 & .817 \\
\bottomrule
\end{tabular}
\end{table}

On charts from our own renderer, no.
A parser that knows how the charts were drawn scores .84--.86 on setup, against .82--.85 for the primary ensemble (Table~\ref{tab:parser}); against the six-reader ensemble the difference is not significant in five of the six periods, and in 2025 the parser is significantly better.
It also reads more accurately (mean absolute error .12--.16 ATR over all 16 values, against .51--.76 for our ensemble) and scores higher on the 13 new rules (mean .954, against .904 and .902 for the two readers).

On new chart styles the order depends on what the parser is told.
As built, it falls to .19--.56, and under the new colours it returns no usable measurements on 690 of the 699 examples, while the ensemble keeps .79--.85.
Told the new style, it recovers to .80--.84, below the ensemble on two styles and above it on three (differences not tested).
The readers need less: the new line colours named in words in the prompt, and on Plotly not even those (Table~\ref{tab:style}).
So the case for a learned reader is not accuracy on a known renderer but charts whose exact colours and geometry are unknown or change; the comparison between supervision targets, which is the main result of this paper, does not depend on this choice.
The measure-then-decide design is common to both: the parser, too, only measures, and the same code decides.

\emph{Takeaway.} If the firm controls the renderer, a hand-written parser is as good or better; the learned reader earns its place when chart styles vary.

\subsection{Usability (RQ5)}\label{sec:res-h5}

A desk needs a side as well as a setup, a way to trade only on confident signals, and an answer in time.

\paragraph{Direction.}
Because each branch of the rule is one-sided, the same reads give the side of the trade with no further model call; a direct classifier gives none.
When the ensemble's setup is right, its side is right on 99.7--100\% of examples in every period (Table~\ref{tab:direction}), and its seven-class setup-and-side macro-F1 is only .01--.02 below its four-class setup macro-F1.
On the same 600 examples, conditional on a correct setup our ensemble gets the side right on 99.3--100\% and the frontier model on 100\%, so the remaining gap is in the setup itself.

\begin{table}[t]
\centering
\caption{Direction (long or short) from the same reads. Seven classes: three setups $\times$ long/short, plus none. Ours: the planned ensemble for each period. Bold: best in each column of a block.}
\label{tab:direction}
\small
\setlength{\tabcolsep}{4pt}
\begin{tabular}{@{}lcccccc@{}}
\toprule
 & 2021 & 2022 & 2023 & 2024 & 2025$\dagger$ & 2026$\dagger$ \\
\midrule
\multicolumn{7}{@{}l}{\emph{Every example of each period, ours}} \\
Setup only (4 classes) & .837 & .847 & .846 & .836 & .817 & .815 \\
Setup and side (7 classes) & .823 & .836 & .832 & .822 & .801 & .799 \\
Side right when setup right & 99.9\% & 100.0\% & 99.9\% & 100.0\% & 99.7\% & 100.0\% \\
\midrule
\multicolumn{7}{@{}l}{\emph{The frontier model's 600 examples per period}} \\
Ours, setup and side & .822 & .851 & .805 & .829 & .790 & .789 \\
gpt-6.2-sol, setup and side & \textbf{.919} & \textbf{.925} & \textbf{.911} & \textbf{.928} & \textbf{.926} & \textbf{.915} \\
Ours, side right when setup right & 99.4\% & \textbf{100\%} & 99.3\% & \textbf{100\%} & \textbf{100\%} & \textbf{100\%} \\
gpt-6.2-sol, side right when setup right & \textbf{100\%} & \textbf{100\%} & \textbf{100\%} & \textbf{100\%} & \textbf{100\%} & \textbf{100\%} \\
\bottomrule
\end{tabular}
\end{table}

\begin{table}[t]
\centering
\caption{Signals on the frontier model's 600 examples per period. A signal is a setup other than none together with its side; it is correct if both match the truth. Precision = correct / emitted; recall = correct / examples with a true setup. Six-reader ensemble (retrained sixth member on 2025--2026); the filter emits the ensemble's signal only when all six readers' own signals agree. Bold: best in the column, and any value whose paired per-period interval of the difference from the best includes zero in every period. Pooled over the six periods; per-period counts and intervals are in Appendix~\ref{app:extra}.}
\label{tab:filter}
\small
\begin{tabular}{@{}lrrrcc@{}}
\toprule
System & emitted & correct & true setups & precision & recall \\
\midrule
Ensemble, every signal & 1{,}210 & 980 & 1{,}240 & 81.0\% & 79.0\% \\
Ensemble, all six readers agree & 672 & 620 & 1{,}240 & \textbf{92.3\%} & 50.0\% \\
gpt-6.2-sol, read then code & 1{,}204 & 1{,}115 & 1{,}240 & \textbf{92.6\%} & \textbf{89.9\%} \\
\bottomrule
\end{tabular}
\end{table}

\paragraph{Selective signals.}
Requiring all six readers to agree, with the threshold chosen on 2020 and then frozen, raises precision from 78--84\% to 88--95\% per period (Table~\ref{tab:filter}).
In every period the difference from the frontier model's precision is between $-3.8$ and $+3.4$ percentage points, and every paired session-block interval of the difference includes zero (Appendix~\ref{app:extra}). On 2025--2026 the six readers include the retrained sixth member.
The cost is recall: the filtered ensemble catches 46--56\% of true setups, against 88--92\% for the frontier model.
The filter trades recall for precision; which operating point suits a use depends on the relative cost of false and missed signals.

\begin{table}[t]
\centering
\caption{Median wall-clock seconds per three-chart example. Our models: one H100 GPU, batch size 1, greedy decoding, logged on 2,724 validation examples. Frontier: median per request on the 600-example subsets, including network time. Bold: fastest.}
\label{tab:latency}
\small
\begin{tabular}{@{}lr@{}}
\toprule
System & median s \\
\midrule
One Qwen3.5-9B reader & \textbf{6.7--6.9} \\
One Gemma-4-12B reader & 9.5--9.9 \\
Six-reader ensemble, readers run one after another on one GPU & 49.5 \\
Six-reader ensemble, one GPU per reader & 10.0 \\
\midrule
gpt-6.2-sol, read then code (2021--2022) & 42 \\
gpt-6.2-sol, read then code (2023--2026) & 145--175 \\
gpt-6.2-sol, rule stated, from the charts & 8.3--16.7 \\
\bottomrule
\end{tabular}
\end{table}

\paragraph{Latency.}
One reader answers in a median 6.7--9.9\,s on one H100 GPU (Table~\ref{tab:latency}); decisions are made every 30 minutes, so this leaves ample margin.
The six-reader ensemble takes 49.5\,s on one GPU, or 10\,s with one GPU per reader.
The frontier model's read-then-code requests took a median 42\,s in 2021--2022 and 145--175\,s in 2023--2026, when it wrote about 8,500--8,800 output tokens per request instead of about 3,000; with the rule stated in its prompt it answered in 8--17\,s.
Frontier latency depends on the service and was not under our control.

\emph{Takeaway.} The same reads give the side, unanimity gives near-frontier precision at about half the recall, and one reader answers in seconds on one GPU.

\section{Discussion and limitations}\label{sec:discussion}

\paragraph{When to use this design.}
The recipe fits a specific kind of problem: the system sees images rather than the data behind them, the decision is a known rule over quantities drawn on the image, and several decisions can be made from the same quantities.
Under those conditions we suggest training a small model to read the quantities and leaving the rule to code.
If the firm also controls how the charts are drawn, a hand-written parser can take the model's place as the reader (Section~\ref{sec:res-parser}).
The third condition is where the design pays most: one fine-tune served all four tasks, gave the side of every setup, and scored .90 on 13 rules the readers were never trained for, each of which a direct classifier would need new labels and a new fine-tune to learn.
Two kinds of evidence support leaving the rule to code.
Our small models did not learn to apply a rule given in words: fine-tuned with it in their prompt they scored below plain direct prediction in 11 of 12 cells, and from the same generation, code's decision beat the model's own setup letter (.640 against .270 for Qwen, .471 against .350 for Gemma, sealed 2022; Section~\ref{sec:res-h1}).
For the frontier model, stating the rule raised setup macro-F1 by .42--.47 on the matched 2021--2022 examples, while the true measurements without the rule raised it by .02--.03 (Table~\ref{tab:ladder}).
Measurement, by contrast, is learnable: after 226 steps our ensemble measures more accurately than the frontier model on every group of measurements, with a tie only on the nine-bar closes in 2023--2025 (Table~\ref{tab:fields}).

\paragraph{Which reading errors matter?}
A reading error matters only when it changes a comparison the rule makes, that is, when it moves a measurement across a threshold or across another level it is compared with; a large error that flips no comparison costs nothing.
Average error therefore misleads: the frontier model has the larger mean error but gets all 18 comparisons of the setup rule right on more examples in every period (.89--.92 against .74--.81 for our ensemble; H3$'$), and about half of the examples with a wrong comparison get the wrong setup for both systems.
In this exploratory diagnostic, that pattern tracked the remaining setup gap of .07--.12.
Anyone using the design should therefore measure, besides mean error, how often each comparison in the rule comes out right.
Training objectives that weight errors by how close they bring a measurement to flipping a comparison, or readers that report uncertainty there, are natural next steps; we did not try them.

\paragraph{Practical choices.}
For setup classification a single reader gets most of the benefit: on the held-out periods the primary ensemble did not beat the best single reader, and on 2021--2024 the six-reader ensemble added only .02--.03.
Reader agreement is the optional extra: requiring all six readers to agree lifts signal precision from 78--84\% to 88--95\%, within four points of the frontier model's in every period, at about half its recall, so it suits uses where a false signal costs more than a missed one.
The measurements are also auditable: a desk can check each value against the chart, which a label does not allow.
A single reader runs on one GPU in 7--10\,s per example, and the charts never leave the firm.

\paragraph{Limitations.}
The main boundary is that all evidence comes from one instrument (NQ) and charts drawn by our own renderer; the five-reader ensemble loses .01--.07 on five restyled renderings, but screenshots from third-party platforms, other instruments and other timeframes are a separate test that we have not run. On the training style a hand-written parser does as well as the ensemble or better, so on our own charts the learned readers offer no gain in accuracy over it (Section~\ref{sec:res-parser}).
The method needs the decision to be an explicit rule over measurable quantities, our labels are those rules rather than market outcomes, and we make no claim that any rule is profitable.
The reference is one hosted model, used through one interface on 600 examples per period, with five of its seven arms run on 2021--2022 only; other frontier models may score differently.
Training settings were shared across backbones rather than tuned, which may explain Phi-4's low score, and at most two seeds were run (one for Phi-4 and the rule-in-prompt models).
Ensembling did not beat the best single reader on the held-out periods, and several analyses were added after earlier results were known (Section~\ref{sec:prereg}).
Finally, the market data cannot be redistributed (see the Code and data availability statement).

\section{Conclusion}\label{sec:conclusion}
On this benchmark, measurement supervision plus the fixed executor improved setup macro-F1 over direct label prediction on all three tested backbones.
On Nasdaq-100 futures charts from 2021 to early 2026, including two held-out periods, this recipe beats direct label prediction by .21--.42 setup macro-F1 for every backbone and period, reaches 87--92\% of a frontier model running the same pipeline, reads the measurements more accurately than that model, and keeps working on new rules and unseen chart styles, on one GPU and without the charts leaving the firm.

\section*{Code and data availability}
The market data are licensed from Databento and cannot be redistributed; chart images, labels, trained weights and saved model outputs are derived from them and are not released either. The author will provide on request the code needed to rebuild the benchmark and the results from one's own one-minute NQ data: the rendering and labelling code, prompts and output formats, training and evaluation scripts with the exact settings and selected checkpoint step of every run, the scripts that write the tables and figures, the dated plans, and a test on synthetic prices that runs without the licensed data.

\section*{Broader Impact Statement}
Systems that read charts and emit trading signals can be used to automate trading decisions.
We make no claim that the rules studied here are profitable, and automated signals can fail in ways a human would notice.
Running the models on premises keeps positions and signals within the firm, which is the setting that motivated this work.

\bibliography{refs}
\bibliographystyle{tmlr}

\clearpage
\appendix
\section{Exact labelling rules}\label{app:rules}
This appendix is enough to reconstruct every label by hand.
The inputs are the 16 measurements and, for the opening-range breakout only, the decision time.
The setup rule evaluates four components, each of which returns long, short or nothing; the label is the first component that fires, in the order failed breakout, breakout (either branch), pullback, and its side is that component's side.
Within one component, if both the long and the short condition hold, long is taken; if the opening-range and previous-day breakout branches fire in opposite directions, the opening-range branch's side is taken.
The other three tasks have no side.

\paragraph{Where the rules come from.}
The setups follow ideas that are common in intraday trading.
Trading a break of the opening range goes back at least to \citet{crabel1990day} and has been studied on futures by \citet{holmberg2013orb}; levels where a price move is expected to stop or reverse, of which the previous day's high and low are simple examples, are the support and resistance levels of technical analysis \citep{osler2000support}; fading a failed breakout, and entering a trend on a pullback to an average price, are both described by \citet{connors1996street}, on daily bars and with a moving average where we use VWAP.
VWAP is a standard execution benchmark \citep{berkowitz1988total}, and the side of VWAP on which price trades has been used as an intraday trend signal \citep{zarattini2023vwap}.
The exact definitions and every threshold below are ours, not those of a published strategy.
They were fixed before any model was run on these tasks, and they make each label unambiguous and computable from levels drawn on the charts; we do not claim that they are optimal or profitable.

All quantities are the 16 measurements of Table~\ref{tab:nums}, signed distances from the current price in ATR units (positive = above).
Write $o$ = open, $v$ = VWAP, $h_p, l_p$ = previous day's high and low, $h_o, l_o$ = opening-range high and low, $h_d, l_d$ = today's high and low, $c^{9}_{\min}, c^{9}_{\max}$ = lowest and highest close of the previous nine one-minute bars, $c^{14}_{\min}, c^{14}_{\max}$ the same over 14 bars, $l^{15}, h^{15}$ = lowest low and highest high of the last 15 one-minute bars, and $l^{30}, h^{30}$ the same over 30 bars.

\paragraph{Setup.}
Let $L = \min(l_p, l_o)$ and $H = \max(h_p, h_o)$.
Each component returns long, short or nothing, with ties resolved as above.
\begin{itemize}
  \item Failed breakout: long if $l^{30} < L$, $-L > 0.25$ and $l_d < L$; short if $h^{30} > H$, $H > 0.25$ and $h_d > H$.
  \item Opening-range breakout: long if $h_o < 0$ and $c^{9}_{\min} \le h_o$; short if $l_o > 0$ and $c^{9}_{\max} \ge l_o$ (both only when more than 40 minutes have passed since the 09:30 open; the gate depends only on the decision time, never changes a true label, and is applied identically to predicted measurements).
  \item Previous-day breakout: long if $h_p < 0$ and $c^{14}_{\min} \le h_p$; short if $l_p > 0$ and $c^{14}_{\max} \ge l_p$.
  \item Trend pullback: long if $-o > 1$, $v < 0$ and $l^{15} - v < 0.25$; short if $-o < -1$, $v > 0$ and $v - h^{15} < 0.25$.
\end{itemize}
Label: \emph{failed breakout} if that component fires; else \emph{breakout} if either breakout component fires; else \emph{pullback} if it fires; else \emph{none}.

\paragraph{Regime.}
With $s = -o$ (move since the open) and position in today's range $p = -l_d/(h_d - l_d)$ ($p = 0.5$ if $h_d = l_d$): up-trend if $s \ge 3$ and $p \ge 0.75$; down-trend if $s \le -3$ and $p \le 0.25$; range otherwise.

\paragraph{VWAP.}
With $d = -v$: class 1 if $d > 1.5$; class 2 if $0 \le d \le 1.5$; class 3 if $-1.5 \le d < 0$; class 4 if $d < -1.5$.

\paragraph{Previous day.}
With $a = -h_p$ and $b = -l_p$: above the previous high if $a > 0$; below the previous low if $b < 0$; otherwise upper half if $a + b \ge 0$, lower half if not.

\section{Definitions used in the analyses}\label{app:defs}
Notation as in Appendix~\ref{app:rules}; when two conditions of a rule hold, the first listed wins.

\paragraph{The 18 comparisons of the setup rule (H3$'$).}
An example counts as ``all 18 right'' if every comparison in the setup rule comes out the same, true or false, on the system's measurements as on the true measurements; an incomplete output counts as wrong.
A system can get the setup right with a wrong comparison (when the comparison does not decide the label), so the share is a diagnostic, not a second accuracy.
The time gate of Appendix~\ref{app:rules} depends only on the decision time and is not a comparison.
The 18 comparisons, grouped by the component they belong to:
\begin{itemize}
  \item Pullback: (1) $-o>1 \wedge v<0$; (2) $-o<-1 \wedge v>0$; (3) $l^{15}-v<0.25$; (4) $v-h^{15}<0.25$.
  \item Opening-range breakout: (5) $h_o<0$; (6) $c^{9}_{\min}\le h_o$; (7) $l_o>0$; (8) $c^{9}_{\max}\ge l_o$.
  \item Previous-day breakout: (9) $h_p<0$; (10) $c^{14}_{\min}\le h_p$; (11) $l_p>0$; (12) $c^{14}_{\max}\ge l_p$.
  \item Failed breakout: (13) $l^{30}<L$; (14) $-L>0.25$; (15) $l_d<L$; (16) $h^{30}>H$; (17) $H>0.25$; (18) $h_d>H$.
\end{itemize}

\paragraph{Noise model (H3).}
For each reader we take the examples on which it returned all 16 finite values, compute its mean absolute error $m_j$ for each measurement $j$ on those examples, add independent Gaussian noise with standard deviation $\sqrt{\pi/2}\,m_j$ (so its mean absolute value is $m_j$) to the true measurements, apply the rule without rounding, and report the mean setup macro-F1 over 20 seeds on the same examples. The noise is fitted and evaluated on the 2021 test examples; it is a calibration of the hypothesis, not a held-out prediction.

\paragraph{The 13 new rules (Table~\ref{tab:newrules}).}
With $d=-v$, $s=-o$, $p=-l_d/(h_d-l_d)$ ($p=0.5$ if $h_d=l_d$), $H$ and $L$ as in Appendix~\ref{app:rules}:
\begin{itemize}
  \item S1: $d>1$; $0\le d\le1$; $-1\le d<0$; $d<-1$.
  \item S2: $s>2$; $s<-2$; otherwise.
  \item S3: $p<1/3$; $p<2/3$; otherwise.
  \item S4: $h_o<0$ (above); $l_o>0$ (below); otherwise (inside).
  \item S5: $\min(|o|,|h_p|,|l_p|,|h_o|,|l_o|)<0.5$; otherwise.
  \item C1: $s>2 \wedge v<0 \wedge l^{15}-v<0.5$; $s<-2 \wedge v>0 \wedge v-h^{15}<0.5$; otherwise.
  \item C2: inside the opening range ($l_o<0<h_o$) $\times$ inside the previous day's range ($l_p<0<h_p$), four classes.
  \item C3: $H<0 \wedge c^{14}_{\min}>H$; $L>0 \wedge c^{14}_{\max}<L$; otherwise.
  \item C4: today's high went above the previous high and price is back below it ($h_d>h_p>0$); the mirror for the low ($l_d<l_p<0$); otherwise.
  \item C5: quiet ($h^{30}-l^{30}<2$) $\times$ large move ($|o|>3$), four classes.
  \item C6: $v<0 \wedge h_o<0$; $v>0 \wedge l_o>0$; otherwise.
  \item C7: $h^{15}\ge h_d-0.1 \wedge c^{9}_{\min}>v$; $l^{15}\le l_d+0.1 \wedge c^{9}_{\max}<v$; otherwise.
  \item C8: if $o>h_p$ (gap up): price still above the previous high ($h_p<0$) or back below it; if $o<l_p$ (gap down): still below the previous low ($l_p>0$) or back above it; otherwise no gap (five classes). The test uses the current price, not the path since the open.
\end{itemize}

\section{Examples from the held-out 2026 period}\label{app:examples}
\begin{figure}[!tp]
\centering
\includegraphics[width=\linewidth]{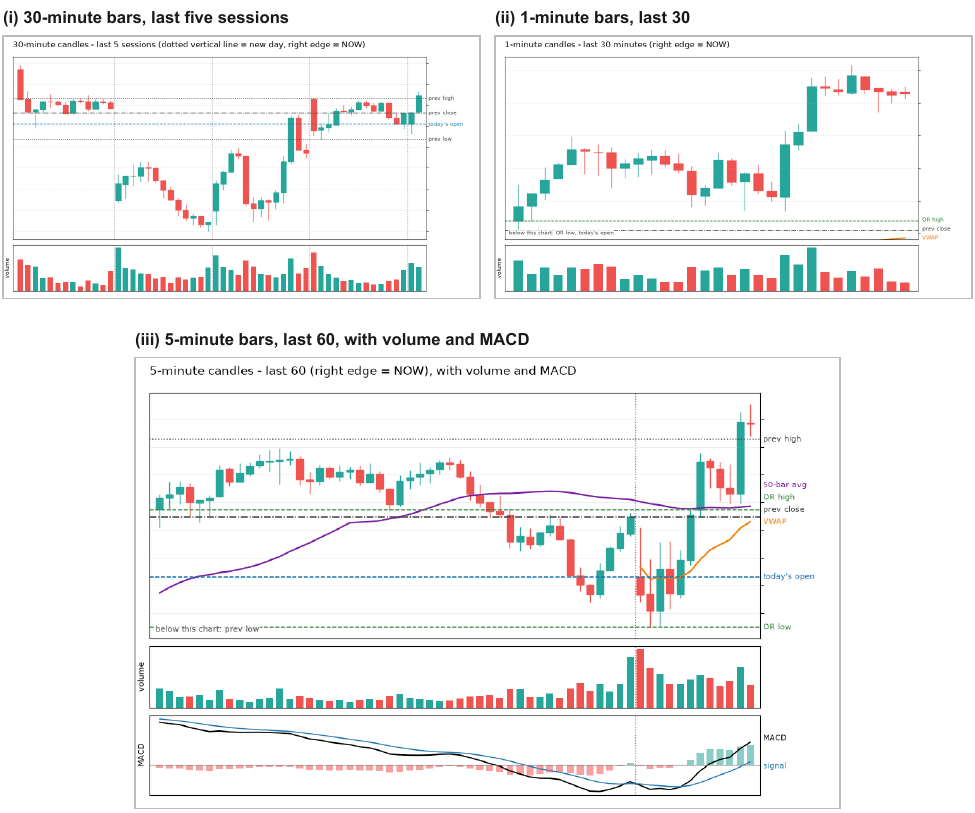}
\caption{A held-out example (2026-01-23, 10:30 ET; true setup: breakout, long): the three source charts as rendered (1000 pixels wide; each system's resizing is described in Sections~\ref{sec:training} and~\ref{sec:frontier}). Lines are named in the right margin; a level outside a chart's price range is named in its corner (``below this chart'').}
\label{fig:example2026}
\end{figure}

This appendix shows the method on one held-out chart: the source charts (Figure~\ref{fig:example2026}), what each system read (Table~\ref{tab:example2026}), and why the setup comes out right while the regime comes out wrong.

On this example our ensemble's reads are closer to the true values on 15 of the 16 measurements and tie on the 16th (mean absolute error 0.40 against 1.24 ATR).
All three systems still get the regime wrong: price is 2.89 ATR above today's open, just under the 3.0 threshold for an up-trend, and both reads put it above (3.20 and 5.10).
A small reading error next to a threshold changes the label, while larger errors on distant levels, such as the previous day's low, change nothing; H3$'$ measures the same sensitivity for the setup rule. Like the truth, both read-then-code systems reach the breakout through the previous-day branch: their 9-bar closes stay above the opening-range high, so the opening-range branch does not fire. The rule-stated arm also returns the correct breakout class.

\paragraph{How the examples were chosen.}
They are taken from the 600 frontier examples of early 2026, which neither system saw before the holdout was scored.
They were chosen by a fixed rule, not by inspection: for each of the seven setup-and-side classes (including none), we list in order of date and decision time the examples on which the true label, our five-reader ensemble and gpt-6.2-sol (read then code) agree, and take the one at index $\lfloor n/2 \rfloor$ (counting from 0). The eligible counts $n$ are 17, 19, 23, 27, 29 and 36 for failed breakout long and short, breakout long and short, and pullback long and short, and 351 for none.
The worked example is the one chosen for breakout, long.
Because of this selection the figures illustrate the classes; they say nothing about accuracy, which is reported in Section~\ref{sec:results}.

\begin{figure}[p]
\centering
\includegraphics[width=\linewidth]{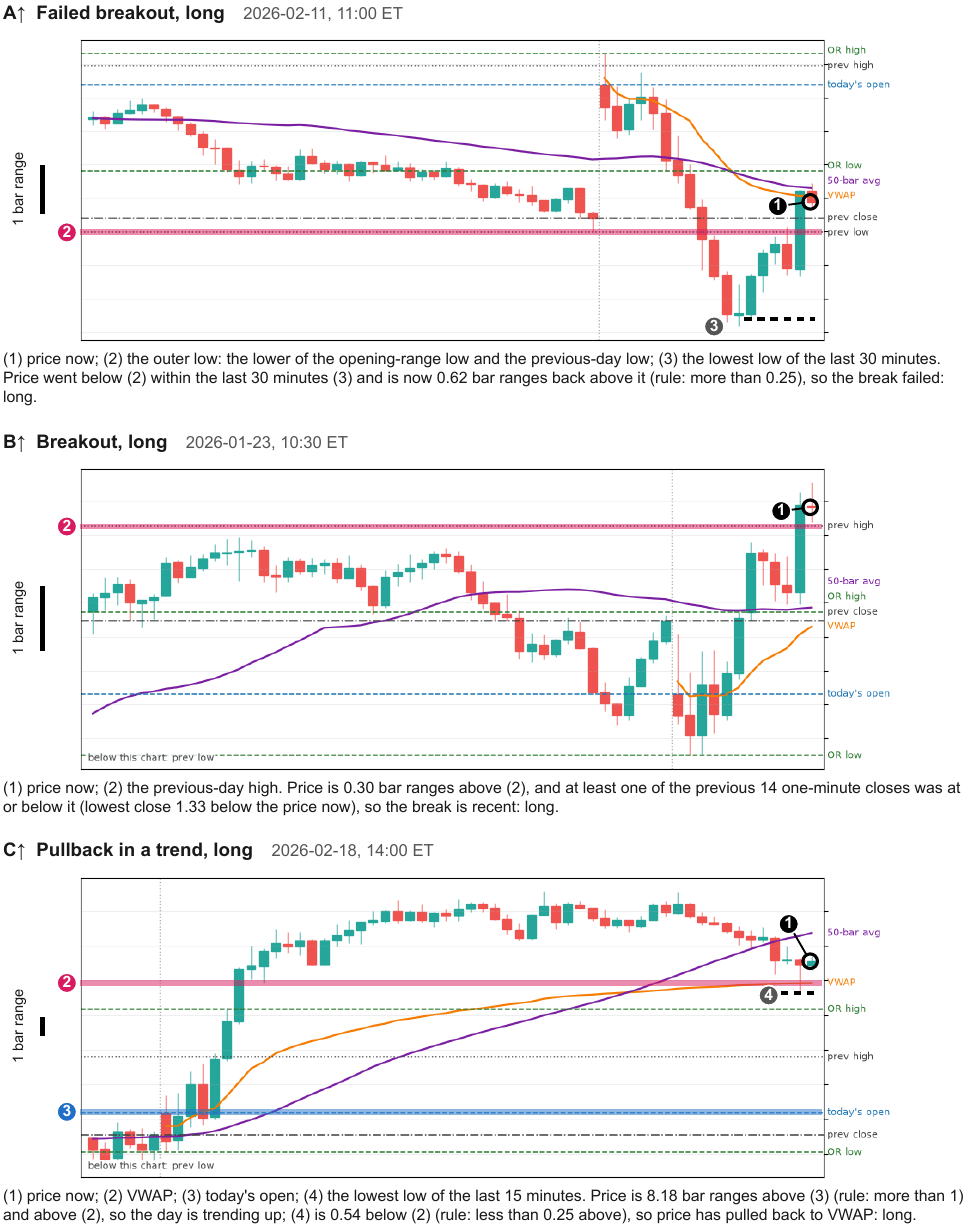}
\caption{Long setups on held-out 2026 examples (five-minute chart, price panel). Marks: (1) price now; pink, the level that triggers the setup; blue, today's open; dashed black, the recent extreme the rule checks. The vertical bar on the left is one mean five-minute bar range, the unit of every measurement. In each panel the true label, our five-reader ensemble and gpt-6.2-sol agree.}
\label{fig:long2026}
\end{figure}

\begin{figure}[p]
\centering
\includegraphics[width=\linewidth]{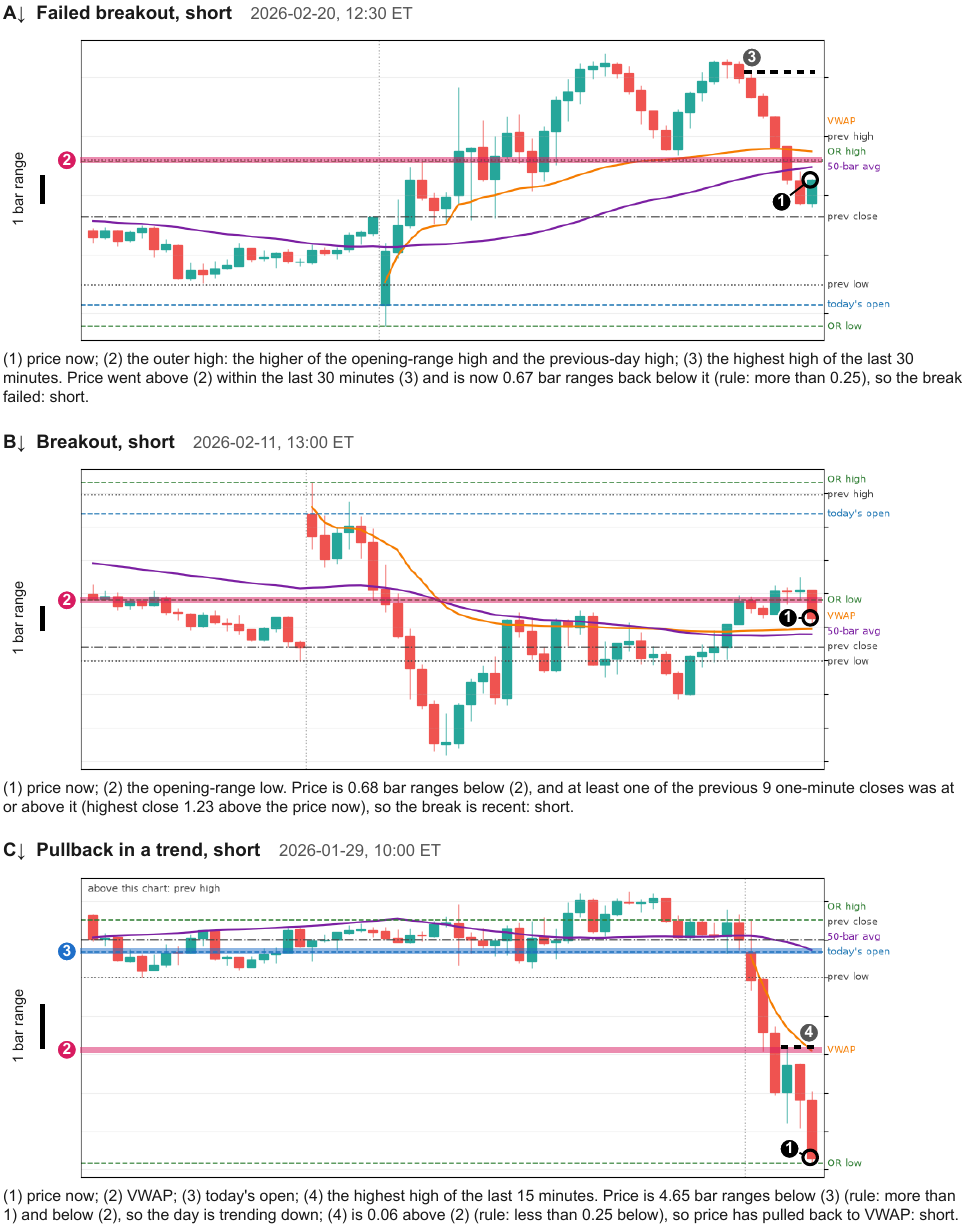}
\caption{Short setups on held-out 2026 examples, the mirror images of Figure~\ref{fig:long2026}; marks as there.}
\label{fig:short2026}
\end{figure}

Figures~\ref{fig:long2026} and~\ref{fig:short2026} show one held-out example of each setup, long and short, chosen by the same rule: the price panel of the five-minute chart, with numbered marks at the true values the rule compares and those values and thresholds under each panel.
Examples with no setup (385 of the 600 true labels) need no picture; Figure~\ref{fig:example2026} shows a complete set of three charts.

\begin{table}[!bp]
\centering
\caption{The example of Figure~\ref{fig:example2026} (2026-01-23, 10:30 ET, held out). Top: the 16 measurements in ATR units, signed distance from the current price (positive = above); ours is the median of the five readers, the planned system for 2026. Bold: the read closer to the true value. Mean absolute error over the 16 values: ours 0.40, gpt-6.2-sol 1.24. Bottom: the decisions that follow; $^\times$ marks a wrong one. The rule-stated arm answers one letter per task, so its setup carries no side.}
\label{tab:example2026}
\footnotesize
\begin{tabular}{@{}lrrr@{}}
\toprule
Measurement & true & ours & gpt-6.2-sol \\
\midrule
VWAP & $-1.86$ & $\mathbf{-2.20}$ & $-3.30$ \\
today's open & $-2.89$ & $\mathbf{-3.20}$ & $-5.10$ \\
previous day's high & $-0.30$ & $-0.50$ & $-0.50$ \\
previous day's low & $-4.38$ & $\mathbf{-6.50}$ & $-7.80$ \\
opening-range high & $-1.63$ & $\mathbf{-1.90}$ & $-2.90$ \\
opening-range low & $-3.84$ & $\mathbf{-4.80}$ & $-6.80$ \\
today's high & $+0.37$ & $\mathbf{+0.40}$ & $+0.70$ \\
today's low & $-3.84$ & $\mathbf{-4.80}$ & $-6.80$ \\
lowest close, previous 9 bars & $-0.65$ & $\mathbf{-0.90}$ & $-1.20$ \\
highest close, previous 9 bars & $+0.24$ & $\mathbf{+0.20}$ & $+0.40$ \\
lowest close, previous 14 bars & $-1.33$ & $\mathbf{-1.50}$ & $-2.30$ \\
highest close, previous 14 bars & $+0.24$ & $\mathbf{+0.20}$ & $+0.40$ \\
lowest low, last 15 bars & $-1.51$ & $\mathbf{-1.70}$ & $-2.70$ \\
highest high, last 15 bars & $+0.37$ & $\mathbf{+0.30}$ & $+0.70$ \\
lowest low, last 30 bars & $-1.77$ & $\mathbf{-2.20}$ & $-3.10$ \\
highest high, last 30 bars & $+0.37$ & $\mathbf{+0.30}$ & $+0.70$ \\
\bottomrule
\end{tabular}
\par\medskip
\begin{tabular}{@{}lllll@{}}
\toprule
System & setup and side & regime & VWAP position & previous day \\
\midrule
true & breakout, long & range & $>$1.5 above & above high \\
ours, read then code & breakout, long & up-trend$^\times$ & $>$1.5 above & above high \\
gpt-6.2-sol, read then code & breakout, long & up-trend$^\times$ & $>$1.5 above & above high \\
gpt-6.2-sol, rule stated & breakout (no side) & up-trend$^\times$ & $>$1.5 above & above high \\
\bottomrule
\end{tabular}
\end{table}

\clearpage

\clearpage

\section{Additional results}\label{app:extra}
This appendix gives the details behind Section~\ref{sec:results}: all four tasks for the primary ensemble (Table~\ref{tab:alltasks}), signal precision and recall per period (Table~\ref{tab:filter-years}), the 13 new rules one by one (Table~\ref{tab:newrules}), and the comparison diagnostic of H3$'$ (Table~\ref{tab:predicates}).

\begin{table}[h]
\centering
\caption{The primary ensemble on all four tasks, every example of each period: macro-F1 [95\% session-block interval]. Six readers on 2021--2024, five on 2025--2026.}
\label{tab:alltasks}
\small
\begin{tabular}{@{}lcccc@{}}
\toprule
Period & setup & regime & VWAP position & previous-day position \\
\midrule
2021 & .837 {\scriptsize[.819, .855]} & .920 {\scriptsize[.907, .932]} & .907 {\scriptsize[.894, .918]} & .945 {\scriptsize[.935, .955]} \\
2022 & .847 {\scriptsize[.827, .864]} & .931 {\scriptsize[.921, .941]} & .906 {\scriptsize[.896, .916]} & .950 {\scriptsize[.939, .960]} \\
2023 & .846 {\scriptsize[.826, .864]} & .931 {\scriptsize[.919, .941]} & .912 {\scriptsize[.901, .923]} & .947 {\scriptsize[.937, .957]} \\
2024 & .836 {\scriptsize[.816, .854]} & .929 {\scriptsize[.916, .939]} & .914 {\scriptsize[.902, .925]} & .957 {\scriptsize[.948, .964]} \\
2025$\dagger$ & .817 {\scriptsize[.796, .837]} & .915 {\scriptsize[.903, .928]} & .896 {\scriptsize[.883, .908]} & .941 {\scriptsize[.929, .952]} \\
2026$\dagger$ & .815 {\scriptsize[.777, .851]} & .909 {\scriptsize[.881, .930]} & .884 {\scriptsize[.856, .910]} & .955 {\scriptsize[.929, .974]} \\
\bottomrule
\end{tabular}
\end{table}

\begin{table}[h]
\centering
\caption{Signals per period on the frontier model's 600 examples (definitions as in Table~\ref{tab:filter}): emitted / correct / true setups, precision and recall [95\% session-block interval]. Six-reader ensemble (retrained sixth member on 2025--2026). The last row of each period is the precision difference with its paired session-block interval (both systems resampled together).}
\label{tab:filter-years}
\footnotesize
\setlength{\tabcolsep}{3pt}
\begin{tabular}{@{}llccc@{}}
\toprule
Period & System & counts & precision & recall \\
\midrule
2021 & ensemble, every signal & 207 / 162 / 197 & 78.3 {\scriptsize[73.3, 83.4]} & 82.2 {\scriptsize[77.5, 86.8]} \\
 & ensemble, unanimous & 120 / 108 / 197 & 90.0 {\scriptsize[84.7, 95.2]} & 54.8 {\scriptsize[48.0, 61.9]} \\
 & gpt-6.2-sol & 194 / 180 / 197 & 92.8 {\scriptsize[89.1, 96.4]} & 91.4 {\scriptsize[87.4, 94.9]} \\
 & unanimous minus gpt-6.2-sol, paired & & $-2.8$ {\scriptsize[$-8.4$, $+2.8$]} & \\
2022 & ensemble, every signal & 212 / 179 / 217 & 84.4 {\scriptsize[78.8, 89.7]} & 82.5 {\scriptsize[77.1, 87.2]} \\
 & ensemble, unanimous & 115 / 107 / 217 & 93.0 {\scriptsize[88.4, 97.1]} & 49.3 {\scriptsize[41.9, 57.2]} \\
 & gpt-6.2-sol & 213 / 197 / 217 & 92.5 {\scriptsize[88.6, 96.1]} & 90.8 {\scriptsize[86.7, 94.4]} \\
 & unanimous minus gpt-6.2-sol, paired & & $+0.6$ {\scriptsize[$-4.7$, $+5.7$]} & \\
2023 & ensemble, every signal & 189 / 152 / 199 & 80.4 {\scriptsize[74.2, 85.8]} & 76.4 {\scriptsize[70.4, 81.7]} \\
 & ensemble, unanimous & 103 / 91 / 199 & 88.3 {\scriptsize[81.7, 93.9]} & 45.7 {\scriptsize[39.5, 52.0]} \\
 & gpt-6.2-sol & 190 / 175 / 199 & 92.1 {\scriptsize[88.6, 95.5]} & 87.9 {\scriptsize[84.0, 91.6]} \\
 & unanimous minus gpt-6.2-sol, paired & & $-3.8$ {\scriptsize[$-11.1$, $+2.8$]} & \\
2024 & ensemble, every signal & 196 / 163 / 204 & 83.2 {\scriptsize[78.5, 87.9]} & 79.9 {\scriptsize[72.3, 86.6]} \\
 & ensemble, unanimous & 124 / 115 / 204 & 92.7 {\scriptsize[87.9, 96.8]} & 56.4 {\scriptsize[48.7, 63.9]} \\
 & gpt-6.2-sol & 197 / 183 / 204 & 92.9 {\scriptsize[89.1, 96.2]} & 89.7 {\scriptsize[84.4, 94.0]} \\
 & unanimous minus gpt-6.2-sol, paired & & $-0.2$ {\scriptsize[$-5.5$, $+5.6$]} & \\
2025$\dagger$ & ensemble, every signal & 202 / 161 / 208 & 79.7 {\scriptsize[74.2, 85.1]} & 77.4 {\scriptsize[70.9, 82.9]} \\
 & ensemble, unanimous & 104 / 99 / 208 & 95.2 {\scriptsize[91.3, 98.9]} & 47.6 {\scriptsize[39.9, 54.8]} \\
 & gpt-6.2-sol & 208 / 191 / 208 & 91.8 {\scriptsize[87.7, 95.5]} & 91.8 {\scriptsize[88.1, 95.2]} \\
 & unanimous minus gpt-6.2-sol, paired & & $+3.4$ {\scriptsize[$-1.7$, $+8.2$]} & \\
2026$\dagger$ & ensemble, every signal & 204 / 163 / 215 & 79.9 {\scriptsize[74.1, 84.6]} & 75.8 {\scriptsize[69.4, 81.6]} \\
 & ensemble, unanimous & 106 / 100 / 215 & 94.3 {\scriptsize[89.7, 98.2]} & 46.5 {\scriptsize[38.8, 53.8]} \\
 & gpt-6.2-sol & 202 / 189 / 215 & 93.6 {\scriptsize[89.2, 97.0]} & 87.9 {\scriptsize[82.8, 92.0]} \\
 & unanimous minus gpt-6.2-sol, paired & & $+0.8$ {\scriptsize[$-4.6$, $+6.9$]} & \\
\bottomrule
\end{tabular}
\end{table}

\begin{table}[h]
\centering
\caption{The 13 new rules on the sealed 2022 test (2,760 examples), applied in code to saved reads; macro-F1 [95\% session-block interval]. $K$ = number of classes. Rules were fixed before the test was opened.}
\label{tab:newrules}
\footnotesize
\setlength{\tabcolsep}{3pt}
\begin{tabular}{@{}llccc@{}}
\toprule
 & Rule & $K$ & Qwen reader & Gemma reader \\
\midrule
S1 & price vs VWAP, $\pm1$ bands & 4 & .899 {\scriptsize[.887, .911]} & .883 {\scriptsize[.869, .897]} \\
S2 & price vs today's open, $\pm2$ & 3 & .943 {\scriptsize[.932, .952]} & .930 {\scriptsize[.919, .942]} \\
S3 & third of today's range & 3 & .905 {\scriptsize[.893, .915]} & .894 {\scriptsize[.882, .906]} \\
S4 & above / inside / below opening range & 3 & .977 {\scriptsize[.971, .983]} & .982 {\scriptsize[.976, .986]} \\
S5 & within 0.5 of a key level & 2 & .860 {\scriptsize[.844, .875]} & .867 {\scriptsize[.851, .881]} \\
C1 & trend with pullback to VWAP & 3 & .847 {\scriptsize[.821, .870]} & .837 {\scriptsize[.810, .861]} \\
C2 & inside opening range $\times$ inside previous range & 4 & .939 {\scriptsize[.929, .949]} & .947 {\scriptsize[.937, .955]} \\
C3 & breakout that held 14 closes & 3 & .960 {\scriptsize[.947, .969]} & .974 {\scriptsize[.965, .982]} \\
C4 & beyond previous high (low), now back below (above) it & 3 & .920 {\scriptsize[.899, .936]} & .909 {\scriptsize[.886, .927]} \\
C5 & quiet last 30 min $\times$ large day move & 4 & .712 {\scriptsize[.693, .729]} & .699 {\scriptsize[.680, .717]} \\
C6 & VWAP and opening-range confluence & 3 & .978 {\scriptsize[.972, .983]} & .983 {\scriptsize[.978, .987]} \\
C7 & new extreme in last 15 min, VWAP side & 3 & .856 {\scriptsize[.842, .870]} & .868 {\scriptsize[.853, .882]} \\
C8 & gap vs previous range $\times$ price back across it now & 5 & .955 {\scriptsize[.938, .968]} & .953 {\scriptsize[.931, .972]} \\
\midrule
 & mean, S1--S5 / C1--C8 / all 13 & & .917 / .896 / .904 & .911 / .896 / .902 \\
\bottomrule
\end{tabular}
\end{table}

\begin{table}[h]
\centering
\caption{The 18 comparisons of the setup rule on the frontier model's 600 examples per period (Appendix~\ref{app:defs}). Any wrong: examples with at least one comparison wrong (an incomplete output counts as wrong and gets the fallback setup); of those, setup still right or setup wrong (the two add up to any wrong). Share: all 18 right. Last column: share difference, ours minus gpt-6.2-sol, with its 95\% paired session-block interval. Ours: the primary ensemble for each period.}
\label{tab:predicates}
\footnotesize
\setlength{\tabcolsep}{4pt}
\begin{tabular}{@{}lrrrcrrrcc@{}}
\toprule
 & \multicolumn{4}{c}{Ours} & \multicolumn{4}{c}{gpt-6.2-sol} & \\
\cmidrule(lr){2-5}\cmidrule(lr){6-9}
Period & \shortstack[r]{any\\wrong} & \shortstack[r]{setup\\right} & \shortstack[r]{setup\\wrong} & share & \shortstack[r]{any\\wrong} & \shortstack[r]{setup\\right} & \shortstack[r]{setup\\wrong} & share & difference \\
\midrule
2021 & 133 & 68 & 65 & .778 & 62 & 34 & 28 & .897 & $-0.118$ {\scriptsize[$-0.155$, $-0.083$]} \\
2022 & 121 & 59 & 62 & .798 & 56 & 26 & 30 & .907 & $-0.108$ {\scriptsize[$-0.162$, $-0.062$]} \\
2023 & 115 & 48 & 67 & .808 & 54 & 20 & 34 & .910 & $-0.102$ {\scriptsize[$-0.135$, $-0.068$]} \\
2024 & 122 & 58 & 64 & .797 & 66 & 33 & 33 & .890 & $-0.093$ {\scriptsize[$-0.143$, $-0.050$]} \\
2025$\dagger$ & 159 & 88 & 71 & .735 & 47 & 21 & 26 & .922 & $-0.187$ {\scriptsize[$-0.248$, $-0.133$]} \\
2026$\dagger$ & 124 & 45 & 79 & .793 & 47 & 12 & 35 & .922 & $-0.128$ {\scriptsize[$-0.168$, $-0.090$]} \\
\midrule
pooled & 774 & 366 & 408 & & 332 & 146 & 186 & & \\
\bottomrule
\end{tabular}
\end{table}

\end{document}